%% file: main.tex
\documentclass{article}

\usepackage{microtype}
\usepackage{graphicx}
\usepackage{booktabs}
\usepackage{xspace}
\usepackage{xurl}
\usepackage[hyperfootnotes=false]{hyperref}

\usepackage[preprint]{icml2027}
\hypersetup{pdfsubject={},pdftitle={Multi-Turn Hierarchical Policies with Consensus Distillation for Dense Video Captioning}}
\makeatletter\renewcommand{\Notice@String}{\textit{Preprint.}}\makeatother
\usepackage{amsmath,amssymb,amsthm}
\usepackage{array}
\usepackage{algorithm,algorithmic}
\newtheorem{proposition}{Proposition}

\newcommand{\method}{\mbox{HiCoD}\xspace}

\icmltitlerunning{Multi-Turn Hierarchical Policies with Consensus Distillation for Dense Video Captioning}

\definecolor{plannerc}{HTML}{575D8C}
\definecolor{executorc}{HTML}{4C6E4B}
\newcommand{\framemark}{\rule{0.55ex}{1.1ex}}
\begin{document}
\twocolumn[
  \icmltitle{Multi-Turn Hierarchical Policies with Consensus Distillation\texorpdfstring{\\}{ }for Dense Video Captioning}

  \begin{icmlauthorlist}
    \icmlauthor{Vivienne Huiling Wang}{aalto}
    \icmlauthor{Tinghuai Wang}{ind}
    \icmlauthor{Joni Pajarinen}{aalto}
  \end{icmlauthorlist}

  \icmlaffiliation{aalto}{Department of Electrical Engineering and Automation, Aalto University, Finland}
  \icmlaffiliation{ind}{Independent Researcher}
  \icmlcorrespondingauthor{Vivienne Huiling Wang}{vivienne.wang@aalto.fi}

  \icmlkeywords{dense video captioning, hierarchical policies, reinforcement learning, consensus distillation}
  \vskip 0.3in
]
\printAffiliationsAndNotice{}

\input{sections/abstract}
\input{sections/intro}
\input{sections/method}
\input{sections/experiments}

\input{sections/related}
\input{sections/conclusion}
\vfilneg

\newpage
\bibliography{main}
\bibliographystyle{icml2027}

\clearpage
\appendix
\onecolumn
\makeatletter\setlength{\@fptop}{0pt}
\def\apptoc{toc}
\def\addcontentsline#1#2#3{\def\apparg{#1}\ifx\apparg\apptoc
  \addtocontents{#1}{\protect\contentsline{#2}{#3}{\thepage}{\@currentHref}}\fi}
\setcounter{tocdepth}{2}
\section*{Contents of the Appendix}
{\setlength{\parskip}{2.4pt}\hypersetup{linkcolor=black}\@starttoc{toc}}
\makeatother
\input{sections/implementation}
\input{sections/proofs}
\input{sections/more_results}

\input{sections/prompts}
\input{sections/qual_app}
\input{sections/mechanisms}
\end{document}

%% file: sections/abstract.tex
\begin{abstract}
Dense video captioning requires deciding which events to describe, when they occur, and how to describe them. A sequence-level reward gives little guidance on which decisions to reinforce. We present \method{}, a hierarchy in which a planner specifies each step as a language subgoal and an executor locates and describes it. To train both policies, we develop a multi-turn hierarchical reinforcement learning algorithm that estimates how each subgoal, interval, and caption changes the expected final score. Even a high-scoring rollout can miss steps that others capture. We propose cross-level consensus distillation, in which agreement among the executor's predictions across rollouts guides which steps enter the plan. The resulting sequence of subgoals and timestamped captions trains both policies. On YouCook2 and ViTT, \method{} surpasses existing methods in captioning and localization with two backbones.
\end{abstract}

%% file: sections/intro.tex
\section{Introduction}
\label{sec:intro}

Dense video captioning (DVC) describes what happens in an untrimmed video and when, using a sequence of timestamped sentences~\citep{krishna2017dense,zhou2018youcook2}. It is a structured generation problem in which a model decides which events to describe, when they occur, and how to describe them. Each decision shapes those that follow. Improving the model requires knowing which of these decisions succeed and which fail, but task metrics score the sequence as a whole.

Recent captioners generate timestamps and sentences as one autoregressive sequence~\citep{zhu2022dvcseq,yang2023vid2seq,zhou2024streaming}. Reinforcement learning (RL) samples complete \emph{rollouts}, \textit{i.e.}, generated event sequences, and optimizes task metrics on them~\citep{wang2018videohrl,mun2019streamlined}. Assigning the sequence score to every token~\citep{rennie2017scst} gives correct and incorrect decisions the same feedback. The score also treats each rollout separately. One rollout may locate and describe the early steps accurately while another captures the later ones. Imitating either rollout discards useful events from the other.

\begin{figure*}[t]
  \centering
  \includegraphics[width=\textwidth]{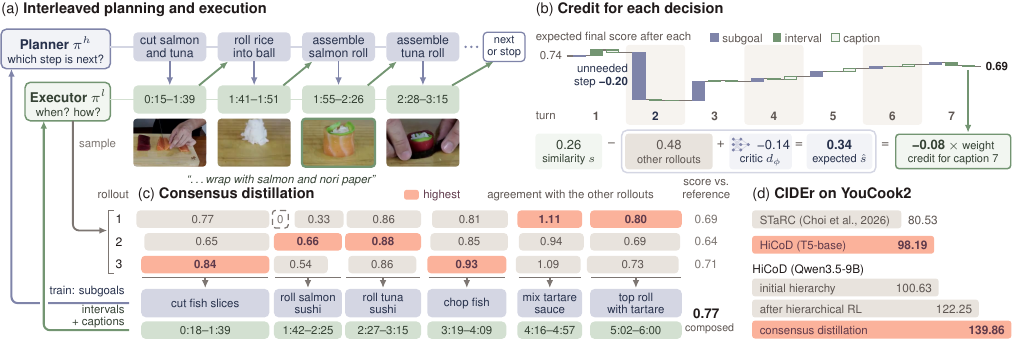}
  \caption{\method{} alternates planning and execution, credits each decision with its effect on the final score, and composes the steps on which several rollouts agree. We select three of $16$ rollouts ($\tau^1$ to $\tau^3$) of the reward-trained 9B policies on a YouCook2 validation video; (a) and (b) follow $\tau^1$. (a)~At each turn, the planner names the next step as a subgoal, and the executor locates and describes it. The planner sees the result before it continues or stops. We show the first four turns. (b)~Each bar spans the expected final score before and after one decision, so consecutive bars connect. We use $256$ Monte Carlo continuations. The subgoal at turn $2$ names a step that the reference does not contain. Below, the credit for caption $7$ is its similarity minus the similarity expected from the other rollouts and a critic network $d_\phi$, times a weight (Figure~\ref{fig:credit}). (c)~In each group, the event with the highest agreement $V$ with the other two rollouts supplies the interval. Neither $\tau^2$ nor $\tau^3$ supports the rice ball (dashed), so the plan omits it. On training videos, the composed sequence trains both policies (Figure~\ref{fig:compose}). (d)~Both backbones exceed STaRC~\citep{choi2026saliency}. The 9B model starts distillation halfway between initial and reward-trained weights.}
  \label{fig:overview}
\end{figure*}

We introduce \method{} (hierarchical policies with consensus distillation). A planner names the next step with a short language subgoal, and an executor locates and describes that step. The planner observes the result before proposing another subgoal or stopping (Figure~\ref{fig:overview}a). The explicit subgoals enable decision-level credit within each rollout and link corresponding steps across rollouts.

Our multi-turn hierarchical RL algorithm estimates how each decision changes the expected \emph{final} score. Different rollouts may reach the same event at different turns. We estimate caption credit relative to how well other rollouts describe the same annotated event, adjusting for the current history, subgoal, and interval. This estimate guides the caption update and adjusts the returns for planning and localization. A subgoal can raise the expected final score even when the predicted interval and caption lower it (Figure~\ref{fig:overview}b).

To learn from complementary steps in different rollouts, we propose cross-level consensus distillation. We use agreement on timing and wording among the executor's predictions to decide which steps enter the plan. Even a low-scoring rollout can supply the interval for a step that others corroborate (Figure~\ref{fig:overview}c). The planner learns the resulting sequence of subgoals, and the executor learns to locate and describe each requested step.

Our main contribution is \method{}, a framework that trains multi-turn hierarchical policies for DVC on the parts of sampled rollouts. Each decision receives credit for its own effect, and the steps that several rollouts support form new training sequences for both policies. With a compact encoder--decoder and with a 9B language model, \method{} surpasses existing methods in captioning and localization on YouCook2 and ViTT. Separate advantages yield higher CIDEr than a shared advantage per event, and composed sequences yield higher CIDEr than imitating the most consistent rollout. With the 9B model, composition also teaches the executor to follow subgoals that skip steps. On ViTT it then locates $75.82\%$ of the requested steps, compared with $44.72\%$ after imitating whole rollouts. Moreover, the policies communicate through language, so other sources can supply the subgoals. Given a reference plan, the same executor reaches higher CIDEr and F1 on both datasets.

%% file: sections/method.tex
\section{Method}
\label{sec:method}

\subsection{Planner--Executor Hierarchy}
\label{sec:hierarchy}

We interleave planning and execution. At turn $k$, the planner $\pi^h_{\theta_h}$ observes the video frames, speech transcript, and earlier subgoals and events $(g_j,e_j)_{j<k}$. Given this history $h_k$, it requests the next step with a short subgoal $g_k$ or emits $\mathtt{STOP}$. For each request, the executor predicts an interval $I_k$ with $\pi^I_{\theta_l}(I_k\mid h_k,g_k)$ and then generates a caption $y_k$ with $\pi^y_{\theta_l}(y_k\mid h_k,g_k,I_k)$. The planner sees both before it decides on the next step (Figure~\ref{fig:overview}a).

A \emph{rollout} $\tau$ consists of $K$ pairs $(g_k,e_k)$ with $e_k=(I_k,y_k)$ followed by $g_{K+1}=\mathtt{STOP}$. Localization and captioning share the executor parameters $\theta_l$. Since the caption depends on the interval, we write $\pi^l_{\theta_l}(e_k\mid h_k,g_k)=\pi^I_{\theta_l}(I_k\mid h_k,g_k)\,\pi^y_{\theta_l}(y_k\mid h_k,g_k,I_k)$. With $\theta=(\theta_h,\theta_l)$, the probability of the rollout given the input $h_1$ is
\begin{equation}
\label{eq:factor}
p_\theta(\tau\mid h_1)=
\prod_{k=1}^{K+1}\pi^h_{\theta_h}(g_k\mid h_k)
\prod_{k=1}^{K}\pi^l_{\theta_l}(e_k\mid h_k,g_k).
\end{equation}

\paragraph{Supervised initialization.}
Annotations contain events but no subgoals. We therefore ask a language model to summarize each of the $M$ annotated events $e_k^\circ$ as a subgoal $g_k^\circ$ (Appendix~\ref{sec:fixed-specs}) and set $g_{M+1}^\circ=\mathtt{STOP}$. Let $h_k^\circ$ contain the input and the earlier pairs $(g_j^\circ,e_j^\circ)_{j<k}$. The planner learns to predict the next subgoal or stop, and the executor learns to generate the annotated event given its subgoal. We minimize
\begin{equation}
\label{eq:sft}
\scalebox{0.89}{$\displaystyle
\mathcal L_{\mathrm{init}}
=-\sum_{k=1}^{M+1}\log\pi^h_{\theta_h}(g_k^\circ\mid h_k^\circ)
-\sum_{k=1}^{M}\log\pi^l_{\theta_l}(e_k^\circ\mid h_k^\circ,g_k^\circ).
$}
\end{equation}

\subsection{Multi-Turn Hierarchical RL with Decision-Level Credit Assignment}
\label{sec:rl}

A step worth describing at one point may be redundant later, once an earlier event covers the same content. We therefore credit each decision with the change it makes to the expected final score, given its history. Each of the $K$ events involves three decisions (subgoal, interval, and caption). Including the final $\mathtt{STOP}$, we index all $3K+1$ decisions in order. Given the prefix $x_t$ before action $a_t$, its probability is $\pi_\theta(a_t\mid x_t)$ under Eq.~\eqref{eq:factor}, where $x_t$ is $h_k$ for a subgoal or $\mathtt{STOP}$, $(h_k,g_k)$ for an interval, and $(h_k,g_k,I_k)$ for a caption. Let $S_K$ be the final score of the rollout, a bounded F1-like score defined in Eq.~\eqref{eq:reward}. The advantage of decision $t$ is
\begin{equation}
\label{eq:adv}
A_t=\mathbb E[S_K\mid x_t,a_t]-\mathbb E[S_K\mid x_t].
\end{equation}
Both terms average over future decisions. The second also averages over $a_t$. Thus $A^g_k$ compares subgoals and stopping at $h_k$, $A^I_k$ compares intervals given $(h_k,g_k)$, and $A^y_k$ compares captions given $(h_k,g_k,I_k)$.

\begin{proposition}[Decision credit and score variation]
\label{prop:credit}
Fix the input and annotation. For differentiable policies with fixed support and a bounded number of turns and tokens, let $J=\mathbb E[S_K]$. The $3K+1$ decisions jointly satisfy
\begin{equation}
\label{eq:pg}
\begin{aligned}
\nabla_\theta J&=\mathbb E\sum_t A_t\nabla_\theta\log\pi_\theta(a_t\mid x_t),\\
S_K-J&=\sum_t A_t,\qquad
\operatorname{Var}(S_K)=\mathbb E\sum_t A_t^2,
\end{aligned}
\end{equation}
and per event,
\[
A^g_k+A^I_k+A^y_k=\mathbb E[S_K\mid h_k,g_k,e_k]-\mathbb E[S_K\mid h_k].
\]
\end{proposition}

Each decision thus contributes to the policy gradient through its own advantage (Appendix~\ref{sec:credit-proof}). Within a turn, a good decision and a poor one may offset each other (Figure~\ref{fig:overview}b), so a single credit for the whole event would hide both.

To score the first $k$ predicted events, we match them to the $M$ annotated events in temporal order and one-to-one, so that two predictions cannot claim the same event. Let $W_k$ be the largest total weight of such a matching. Replacing the match count in F1 by $W_k$ gives the score $S_k$, and each event is rewarded with the change it makes,
\begin{equation}
\label{eq:reward}
S_k=\frac{2W_k}{k+M},\qquad r_k=S_k-S_{k-1},\qquad S_0=0.
\end{equation}
The rewards of a rollout thus sum to its final score $S_K$ (Appendix~\ref{sec:reward-proof}), while each event receives its own feedback as soon as it is complete. Good timing earns credit by itself, but a good caption only at the right time. The weight of matching a prediction $e=(I,y)$ to an annotation $e^\circ=(I^\circ,y^\circ)$ is thus
\begin{equation}
\label{eq:pair}
w(e,e^\circ)=\tfrac12\,\mathrm{loc}(I,I^\circ)\bigl(1+\mathrm{sim}(y,y^\circ)\bigr),
\end{equation}
where $\mathrm{loc}$ is the fraction of temporal intersection-over-union (IoU) thresholds $\{0.3,0.5,0.7,0.9\}$ reached and $\mathrm{sim}$ averages scaled METEOR and CIDEr-D (Appendix~\ref{sec:hrl-details}). A redundant event adds nothing to $W_k$ but increases $k+M$, so it lowers any positive score. The planner therefore learns to stop once continuing is expected to lower the score.

\begin{figure}[t]
  \centering
  \includegraphics[width=\columnwidth]{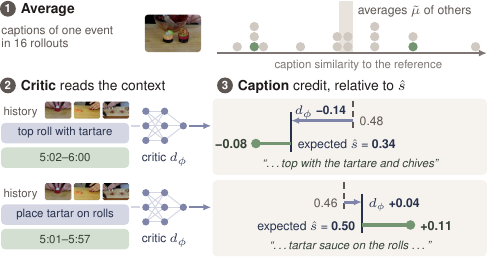}
  \caption{Separating the credit for a caption from the credit for its subgoal and interval. (1)~For each caption, we average the similarities of the other rollouts for the same event, regardless of turn, and smooth toward the batch mean. (2)~A critic network $d_\phi$ reads the history, subgoal, and interval, and shifts this average to the estimate $\widehat s$ for this context. (3)~The signed differences are $s-\widehat s$. Multiplying by $\mathrm{loc}/(K+M)$ gives the caption credit $C_k$. The subgoal and interval are scored with $\widehat s$ in place of $s$. The upper example is caption $7$ of Figure~\ref{fig:overview}b.}
  \label{fig:credit}
\end{figure}

An event can score low because its subgoal or interval is poorly chosen or because its caption is poorly worded. We sample several rollouts per video and compare each caption with those that other rollouts give the same event. Suppose a completed rollout matches event $k$ to annotation $j$, and let $s_{kj}=\mathrm{sim}(y_k,y_j^\circ)$ be the similarity of its caption to the annotated one. We average the similarities of captions matched to $j$ in other rollouts, regardless of turn (Appendix~\ref{sec:mechanism-alignment}). Since few rollouts may match an annotation, we smooth this average toward the batch mean and denote the result by $\widetilde\mu_{kj}$. The rollouts reach the event through different histories, so a critic head $d_\phi$, trained to predict the remaining error, adjusts $\widetilde\mu_{kj}$ to the current context $x=(h_k,g_k,I_k)$ (Figure~\ref{fig:credit}). This gives the expected similarity $\widehat s_{kj}$. A high $s_{kj}$ may only mean that the event is easy to describe, so we credit the caption with the difference,
\begin{equation}
\label{eq:credit}
\widehat s_{kj}=\widetilde\mu_{kj}+d_\phi(x,j),\;\; C_k=\frac{\mathrm{loc}(I_k,I_j^\circ)}{K+M}(s_{kj}-\widehat s_{kj}),
\end{equation}
where $\mathrm{loc}/(K+M)$ is the weight of $s_{kj}$ in $S_K$. The credit is thus what the caption contributes to $S_K$ minus what it is expected to contribute, which estimates its advantage $A^y_k$. A caption better than expected gains credit, and a worse one loses credit. Unmatched captions receive $C_k=0$. In the upper example of Figure~\ref{fig:credit}, the critic lowers the average from $0.48$ to $0.34$, so the caption, at $0.26$, loses credit.

\begin{figure*}[t]
  \centering
  \includegraphics[width=\textwidth]{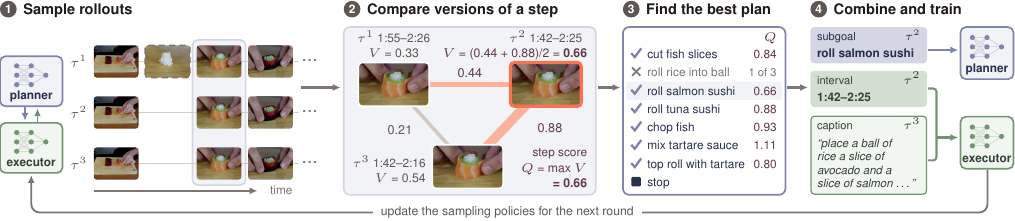}
  \caption{Composing one training target from several rollouts for the video of Figure~\ref{fig:overview}. (1)~The policies process the video several times. (2)~Each rollout gives its own version of a step. The agreement $V$ of a version averages its pairwise agreements with the others (lines) and is highest for the best version. (3)~The best plan is a sequence of steps in their best versions. The rice ball appears in only one rollout and is left out. (4)~For training, each step combines the interval of its best version with the most typical subgoal and caption.}
  \label{fig:compose}
\end{figure*}

The reward $r_k$ scores the event that a subgoal leads to, so it varies with the wording of the caption even for the same subgoal and interval. We therefore judge both by what the event would score with a caption of the expected similarity. In $S_K$, a matched event contributes $\mathrm{loc}(I_k,I_j^\circ)(1+s_{kj})/(K+M)$, so replacing $s_{kj}$ by $\widehat s_{kj}$ subtracts $C_k$. The adjusted rewards $\widetilde r_k=r_k-C_k$ thus sum to
\[
  \sum_{k=1}^K\widetilde r_k=\sum_{(k,j)\,\mathrm{matched}}\frac{\mathrm{loc}(I_k,I_j^\circ)}{K+M}\bigl(1+\widehat s_{kj}\bigr).
\]
An accurate $\widehat s_{kj}$ is the average similarity of the captions possible in this context, so $C_k$ averages to zero. Subtracting $C_k$ thus leaves the average credit of the subgoal and interval unchanged but makes it vary less with the wording (conditions in Appendix~\ref{sec:credit-proof}), \textit{i.e.}, $C_k$ is a control variate~\citep[Section~7.4]{sutton2018rl}.

We train a value critic on the adjusted rewards and estimate $A^g_k$ and $A^I_k$ with generalized advantage estimation (GAE)~\citep{schulman2016gae}. For captions, the rescaled $C_k$ serves as the advantage. We update both policies with clipped PPO~\citep{schulman2017ppo} (Appendix~\ref{sec:hrl-details}).

\subsection{Cross-Level Consensus Distillation}
\label{sec:opd}

Each rollout for a video may capture steps that others miss, and several rollouts may describe the same step. Each gives its own version of the step, \textit{i.e.}, a subgoal, an interval, and a caption. Minimum Bayes risk (MBR) distillation~\citep{finkelstein2023mbrqe,lyu2026mbrdistill} trains on the one rollout that agrees most with the others. We instead collect the best versions from all rollouts, select a sequence of them as the best plan, and train both policies on it (Figure~\ref{fig:compose}).

The sampling policies, a copy of the planner and executor, generate $N$ independent rollouts per video. To obtain varied targets, we compose one from each of several random subsets $\mathcal T$ of $n\ge2$ complete, nonempty rollouts.

To find the versions of a step, we take each event in turn and look in every other rollout for an event with a similar interval and subgoal. This event and those found form the set $\mathcal E(u)$ of versions of one step $u$. We use the steps found in at least two rollouts (Appendix~\ref{sec:opd-details}).

The best version is the one that the other rollouts reproduce most closely. The agreement of a version with interval and caption $z=(I,y)$ from rollout $\tau^i$ is thus the average weight of its best match in each other rollout,
\begin{equation}
\label{eq:value}
V(z)=\frac{1}{n-1}\sum_{j\in\mathcal T\setminus\{i\}}m(z,\tau^j),
\end{equation}
where $m(z,\tau^j)=\max_{z'\in\tau^j}\bar w(z,z')$ and, since neither event is a reference, $\bar w(z,z')=\tfrac12(w(z,z')+w(z',z))$ averages Eq.~\eqref{eq:pair} over both directions. Since $V(z)$ averages over $n-1$ independent rollouts, it is an unbiased estimate of how well a given $z$ matches a new rollout, with variance proportional to $1/(n-1)$ (conditions in Appendix~\ref{sec:agreement-proof}). The best version gives the step its score, $Q(u)=\max_{z\in\mathcal E(u)}V(z)$.

Rollouts divide a video into steps differently, so there are more best versions than the video has steps, and most of them overlap. From these versions we select the best plan $P$, a short sequence in temporal order without repeats. Adding a step never lowers the sum of the step scores, so we weigh this sum against the length of the plan, as F1 does,
\begin{equation}
\label{eq:plan}
P^\star\in\arg\max_{P\in\mathcal P} F_c(P),\qquad
F_c(P)=\frac{2\sum_{u\in P}Q(u)}{c|P|+\bar M},
\end{equation}
where $c\ge0$ is the cost per step and $\bar M$ is the mean length of the $n$ rollouts. $F_c$ has the form of Eq.~\eqref{eq:reward}, with agreement in place of annotations. The plans $\mathcal P$ contain at most $K_{\max}$ steps in temporal order, with little overlap between neighbors to avoid repeats. Dynamic programming searches them for the best plan, whose score is at least that of any rollout whose steps form a plan in $\mathcal P$ (Appendix~\ref{sec:plan-proof}).

The best version need not have the best wording. For each planned step, we keep the interval $I^\star$ of its best version but take the most typical caption $y^\star$, \textit{i.e.}, the one most similar on average to those of the other versions, weighted by their overlap with $I^\star$. We choose the subgoal $g^\star$ in the same way by word overlap (Appendix~\ref{sec:opd-details}). These steps and a final $\mathtt{STOP}$ form the target $\tau^\star(\mathcal T)$. The student policies minimize
\begin{equation}
\label{eq:opd}
\mathcal L_{\mathrm{con}}=-\mathbb E_{\mathcal T}
\log p_\theta\bigl(\tau^\star(\mathcal T)\mid h_1\bigr).
\end{equation}
By Eq.~\eqref{eq:factor}, the planner learns the subgoals and when to stop, and the executor learns to locate and describe each step. Distillation thus works across levels: agreement among the executor's events decides which subgoals the planner learns, and the chosen plan decides which events the executor learns. In each round, we sample rollouts for new videos, train the student on their targets, and update the sampling policies with an exponential moving average of~the~student~(Appendix~\ref{sec:opd-details}).

%% file: sections/experiments.tex
\section{Experiments}
\label{sec:exp}

\subsection{Experimental Setup}
\label{sec:setup}

\input{sections/tab_main}

\paragraph{Datasets and metrics.}
YouCook2~\citep{zhou2018youcook2} describes cooking steps in full sentences. ViTT~\citep{huang2020vitt} covers a broader range of instructional videos with short event tags. We evaluate on ViTT test and, following prior work~\citep{kim2025hicm2,sali4vid2025,choi2026saliency}, on YouCook2 validation because the YouCook2 test captions are not public. We use validation data for tuning, ablations, and diagnostics. For our models, Table~\ref{tab:main} reports the first run of the final training stage. Table~\ref{tab:seeds} includes validation means and standard errors over three seeds.

We score captions with CIDEr~\citep{vedantam2015cider}, METEOR~\citep{banerjee2005meteor}, and BLEU-4~\citep{papineni2002bleu}, and localization with recall, precision, and F1. We average over IoU thresholds $\{0.3,0.5,0.7,0.9\}$. Most ViTT evaluation videos have two or three reference annotations; we score each separately and average (Appendix~\ref{sec:decoding}). SODA$_c$~\citep{fujita2020soda} evaluates the event sequence. We compute score differences before rounding.

\paragraph{Models and inputs.}
T5-base~\citep{raffel2020t5} starts from Vid2Seq~\citep{yang2023vid2seq}, as in recent captioners~\citep{kim2025hicm2,choi2026saliency}. We equip frozen Qwen3.5-9B~\citep{qwen35card} with one low-rank adapter~\citep{hu2022lora} per policy and train on additional videos. Both models read frame features, transcripts, and predicted step boundaries. The 9B model also receives timestamped visual keywords, which name objects and actions in successive windows of the video. Both executors see past events and the current subgoal. Only the 9B executor sees past subgoals (Appendix~\ref{sec:sft-details}). The boundary detectors and keyword classifiers are cross-fitted on the target training split (Appendix~\ref{sec:hier-process-details}). A frozen Qwen4-35B-A3B~\citep{qwen4card} derives subgoals from annotated events for supervised initialization (Appendix~\ref{sec:fixed-specs}).

Two YouCook2 videos used in the shared visual training of the 9B model also appear in the ViTT test set. With predictions held fixed, excluding them from scoring changes each 9B test metric by at most $0.04$ points. Appendix~\ref{sec:hier-process-details} reports the same check for T5.

\paragraph{Distillation and evaluation.}
After RL, we distill T5 for one round on whole videos and shorter windows with at least two complete annotated events. For 9B \method{}, we average weights across three RL seeds. Student and sampling policies start at the \emph{midpoint} between this average and the supervised weights~\citep{lin2024alignmenttax}, which preserves more variation for composition (Section~\ref{sec:stages}). We distill for $48$ rounds and select the moving average at round $16$, $32$, or $48$ by validation CIDEr ($48$ on both datasets). We decode each video once, with beam search for T5 or greedily with a $0.01$-second boundary margin for 9B (Appendix~\ref{sec:decoding}).

\subsection{Main Results}
\label{sec:main-results}

On both datasets, \method{} improves captioning (CIDEr, SODA$_c$) and localization (F1) over the existing methods in Table~\ref{tab:main}. With T5-base, CIDEr rises from STaRC's $80.53$ to $98.19$ on YouCook2 and from $56.04$ to $62.09$ on ViTT. F1 reaches $40.00$ and $50.15$, respectively, with gains in both recall and precision. With 9B, CIDEr and F1 reach $139.86$ and $45.71$ on YouCook2 and $74.93$ and $52.48$ on ViTT test.

Against STaRC, both models improve CIDEr, METEOR, F1, recall, and precision with $95\%$ intervals excluding zero (Appendix~\ref{sec:pairs}). Appendix~\ref{sec:more_qual} shows three complete outputs.

\paragraph{One-level baselines.}
Using the same 9B backbone, inputs, and videos, we train one policy to generate events directly. Sequence-level RL assigns all tokens the normalized episode score $S_K$~\citep{rennie2017scst,shao2024deepseekmath}. Adding MBR distillation~\citep{finkelstein2023mbrqe} trains this policy to imitate the output with the highest mean $S_K$ against the other complete outputs. MBR fixes the teacher after one RL run. \method{} updates its sampling policies each round (Appendix~\ref{sec:one-level}). The full \method{} system exceeds the MBR baseline by $23.15$ CIDEr points on YouCook2 and $7.93$ on ViTT, with higher METEOR, BLEU-4, and precision.

\input{sections/tab_ablation}

\subsection{Ablation Study}
\label{sec:stages}

Paired $95\%$ intervals exclude zero for the CIDEr gains of reward training, of consensus distillation, and of the full method over every variant in Table~\ref{tab:ablations} (Table~\ref{tab:pairs}).

\paragraph{Decision-level credit.}
Do separate advantages for planning, localization, and captioning improve the policy? Our~9B control replaces all three advantages within each event with their token-weighted mean for the policy update. The rewards and critic stay the same. Before distillation, separate advantages yield higher validation CIDEr for all three seeds (Table~\ref{tab:seeds}). The mean rises from $112.96$ to $118.27$ on YouCook2 and from $64.50$ to $66.95$ on ViTT.

\paragraph{Reward training.}
RL improves on the supervised hierarchy (Table~\ref{tab:ablations}). CIDEr rises from $100.63$ to $122.25$ on YouCook2 and from $60.21$ to $69.97$ on ViTT validation. F1 and BLEU-4 also rise. These gains reflect policy optimization, credit estimation, and weight averaging. The models predict fewer events with higher precision, consistent with the redundancy penalty in Eq.~\eqref{eq:reward}.

\begin{figure*}[t]
\centering
\includegraphics[width=\textwidth]{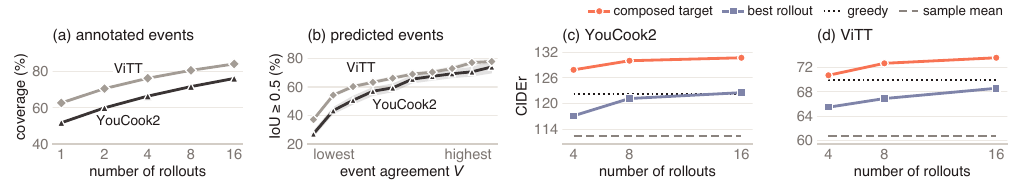}
\caption{Rollouts sampled from the reward-trained 9B policies on validation videos. (a)~Fraction of annotated events localized by at least one of $n$ rollouts. (b)~Match rate of predicted events by agreement $V$ with the other $15$ rollouts. We average over references (bands show $95\%$ intervals). Both panels use IoU $\ge 0.5$. (c,~d)~Target CIDEr before distillation. We compare composing steps from $n$ rollouts with selecting the whole rollout with highest length-normalized event agreement. The other curves show greedy decoding and the mean for a single random rollout (Appendix~\ref{sec:origin}).}
\label{fig:consensus}
\end{figure*}

\paragraph{Starting point of consensus distillation.}
RL increases agreement between rollouts more than agreement with human annotations. On ViTT, the mean $S_K$ (Eq.~\eqref{eq:reward}) of whole rollouts rises from $0.25$ to $0.62$ when other rollouts of the same model on the same video serve as references. Against human references it rises from $0.25$ to $0.34$. The same pattern holds on YouCook2 (Appendix~\ref{sec:origin}). This gap suggests that RL narrows the output distribution of the policy.

The midpoint partially reverses this narrowing and preserves more variation for composition. Its CIDEr scores of $118.65$ on YouCook2 and $68.30$ on ViTT retain most of the gain from RL. On the first training batch, the midpoint yields lower event agreement $V$ than the reward-trained policies ($0.47$ vs.\ $0.71$ on YouCook2 and $0.44$ vs.\ $0.64$ on ViTT). Compared with starting from the reward-trained weights, the midpoint yields $4.58$ and $2.35$ more CIDEr points after distillation at similar F1.

\paragraph{Consensus distillation.}
Distillation brings validation CIDEr to $139.86$ on YouCook2 and $77.49$ on ViTT, gains of $17.61$ and $7.52$ over event-reward RL. METEOR, BLEU-4, and SODA$_c$ also improve. On YouCook2, predictions shorten from $6.96$ to $5.92$ events per video. Precision rises from $46.96$ to $51.59$ while recall moves from $43.23$ to $41.03$. F1 stays close to its reward-trained level on both datasets. Distilling directly from the supervised policies and then training with event rewards favors recall (Appendix~\ref{sec:order}).

\paragraph{Results with T5-base.}
With greedy decoding, event rewards raise CIDEr from $78.18$ to $93.00$ on YouCook2 and from $53.77$ to $58.56$ on ViTT, and improve F1 on both. Distillation raises CIDEr to $97.71$ and $60.58$, respectively, with gains in METEOR, SODA$_c$, and BLEU-4 (Table~\ref{tab:t5-stages}).

\subsection{Analysis of Cross-Rollout Consensus}
\label{sec:targets}

\paragraph{Coverage and agreement.}
Sampling $16$ rollouts instead of $1$ from the reward-trained 9B policies raises the fraction of annotated events localized at IoU $\ge 0.5$ from $51.74\%$ to $76.24\%$ on YouCook2 and from $62.70\%$ to $84.25\%$ on ViTT (Figure~\ref{fig:consensus}a). Agreement $V$ helps identify which predictions match an annotation. From the lowest to highest agreement decile, the fraction of predicted events that reach this threshold rises from $27.11\%$ to $74.08\%$ on YouCook2 and from $37.14\%$ to $77.90\%$ on ViTT (Figure~\ref{fig:consensus}b).

\paragraph{Quality of the targets.}
Composing steps from four rollouts yields higher CIDEr than selecting the best of $16$ by length-normalized event agreement (Figure~\ref{fig:consensus}c, d). The targets score $127.89$ vs.\ $122.56$ on YouCook2 and $70.72$ vs.\ $68.58$ on ViTT. Of plans composed from $16$ rollouts, only $0.46\%$ on YouCook2 and $2.04\%$ on ViTT have every interval in one rollout, matching boundaries exactly regardless of wording (Appendix~\ref{sec:origin}). Appendix~\ref{sec:mechanism-targets} compares targets before distillation at equal event counts per video.

\begin{figure}[t]
\centering
\includegraphics[width=\columnwidth]{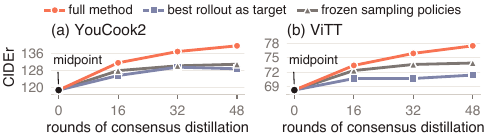}
\caption{Validation CIDEr of the student's moving average during 9B distillation. With frozen sampling policies, only the student and its average change.}
\label{fig:rounds}
\end{figure}

\paragraph{Learning from the targets.}
For distillation we sample fresh rollouts on training videos. Two 9B students start at the midpoint with identical sampling and update rules. Each student learns from three targets per eligible video, one per subset (Appendix~\ref{sec:opd-details}). One student imitates the rollout with the highest length-normalized event agreement in each subset. The student trained on composed targets scores $11.01$ CIDEr points higher on YouCook2 and $6.07$ higher on ViTT in single-pass decoding (Table~\ref{tab:ablations}).

\paragraph{Updating the sampling policies.}
With frozen sampling policies, the midpoint generates targets for new videos throughout training. Updating the sampler from the student improves CIDEr at all three evaluations. The final gains are $8.82$ CIDEr on YouCook2 and $3.58$ on ViTT (Figure~\ref{fig:rounds}).

\paragraph{Length-matched plans.}
Does distillation help because the model predicts fewer events? Each round we tune $c$ to match the mean length of training targets to that of sampled rollouts. The resulting model predicts about as many events as the reward-trained model but gains $8.34$ CIDEr on YouCook2 and $3.78$ on ViTT and improves F1 on both. It also exceeds the best-rollout model by $1.75$ and $2.33$ CIDEr points, respectively. The default $c=1.3$ yields shorter plans and higher CIDEr, METEOR, and precision.

\input{sections/requests}

%% file: sections/tab_main.tex
\begin{table*}[t]
\centering
\caption{Dense video captioning ($\times100$). Published scores follow~\citet{choi2026saliency}. PDVC is reproduced by~\citet{cm2_2024} and $^\dagger$ by~\citet{kim2025hicm2}. DIBS uses CLIP features, with precision from~\citet{wu2024dibs}. The first block omits pretraining on narrated videos. All 9B systems share inputs and additional training videos (Appendix~\ref{sec:impl}). Our results use one final model per method and dataset.}
\label{tab:main}
\fontsize{7.3}{8.4}\selectfont
\setlength{\tabcolsep}{1.6pt}
\begin{tabular*}{\textwidth}{@{\extracolsep{\fill}}lrrrrrrrrrrrrrr@{}}
\toprule
 & \multicolumn{7}{c}{YouCook2 (validation)} & \multicolumn{7}{c}{ViTT (test)} \\
\cmidrule{2-8}\cmidrule{9-15}
method & CIDEr & METEOR & SODA$_c$ & BLEU-4 & F1 & rec. & prec. & CIDEr & METEOR & SODA$_c$ & BLEU-4 & F1 & rec. & prec. \\
\midrule
PDVC~\citep{wang2021pdvc} & 29.69 & 5.56 & 4.92 & 1.40 & 26.81 & 22.89 & 32.37 & -- & -- & -- & -- & -- & -- & -- \\
CM$^2$~\citep{cm2_2024} & 31.66 & 6.08 & 5.34 & 1.63 & 28.43 & 24.76 & 33.38 & -- & -- & -- & -- & -- & -- & -- \\
E$^2$DVC~\citep{e2dvc2025} & 34.26 & 6.11 & 5.39 & 1.68 & 28.87 & 25.01 & 34.13 & -- & -- & -- & -- & -- & -- & -- \\
CACMI~\citep{cacmi2026} & 34.83 & 6.21 & 5.57 & 1.70 & 29.34 & 25.54 & 34.63 & -- & -- & -- & -- & -- & -- & -- \\
\midrule
Streaming Vid2Seq~\citep{zhou2024streaming} & 32.90 & 7.10 & 6.00 & -- & 24.10 & -- & -- & 25.20 & 5.80 & 10.00 & -- & 35.40 & -- & -- \\
DIBS~\citep{wu2024dibs} & 44.44 & 7.51 & 6.39 & -- & 31.43 & 26.24 & 39.18 & -- & -- & -- & -- & -- & -- & -- \\
Vid2Seq$^\dagger$~\citep{yang2023vid2seq} & 66.29 & 12.41 & 9.87 & 5.64 & 31.08 & 30.38 & 31.81 & 48.84 & 9.51 & 14.99 & 0.71 & 46.21 & 45.89 & 46.53 \\
HiCM$^2$~\citep{kim2025hicm2} & 71.84 & 12.80 & 10.73 & 6.11 & 32.51 & 32.51 & 32.51 & 51.29 & 9.66 & 15.07 & 0.86 & 45.98 & 45.00 & 47.00 \\
Sali4Vid~\citep{sali4vid2025} & 75.80 & 13.54 & 10.28 & 6.35 & 33.61 & 31.11 & 36.57 & 53.87 & 10.05 & 15.08 & 0.91 & 46.58 & 44.31 & 49.10 \\
STaRC~\citep{choi2026saliency} & 80.53 & 13.86 & 10.73 & 6.75 & 34.34 & 31.53 & 37.70 & 56.04 & 10.49 & 15.01 & 0.89 & 44.34 & 40.02 & 49.72 \\
\midrule
one-level RL (Qwen3.5-9B) & 114.02 & 17.99 & 15.57 & 9.96 & 44.79 & \textbf{43.39} & 46.28 & 65.64 & 12.04 & 17.71 & 1.15 & 51.34 & 48.73 & 54.25 \\
\quad + MBR distillation & 116.71 & 18.37 & 15.67 & 10.03 & 45.11 & 43.38 & 46.99 & 67.00 & 12.21 & 17.76 & 1.25 & 51.23 & 48.47 & 54.33 \\
\midrule
\method{} (T5-base) & 98.19 & 15.95 & 12.87 & 8.32 & 40.00 & 36.73 & 43.90 & 62.09 & 11.45 & 17.12 & 0.91 & 50.15 & 47.82 & 52.73 \\
\method{} (Qwen3.5-9B) & \textbf{139.86} & \textbf{19.88} & \textbf{16.66} & \textbf{11.96} & \textbf{45.71} & 41.03 & \textbf{51.59} & \textbf{74.93} & \textbf{13.18} & \textbf{18.55} & \textbf{1.53} & \textbf{52.48} & \textbf{49.94} & \textbf{55.29} \\
\bottomrule
\end{tabular*}
\end{table*}

%% file: sections/tab_ablation.tex
\begin{table*}[t]
\centering
\caption{9B ablations on validation videos with greedy decoding. Scores are scaled by $100$. \emph{ev.} gives the mean number of predicted events per video. Each row ending in RL averages weights over three runs. Each distilled model uses one distillation run. The full method starts distillation at the midpoint. The lower block varies training order, initialization, targets, sampler, or plan length (Appendices~\ref{sec:opd-details} and~\ref{sec:order}).}
\label{tab:ablations}
\scriptsize
\setlength{\tabcolsep}{1.3pt}
\begin{tabular*}{\textwidth}{@{\extracolsep{\fill}}lrrrrrrrrrrrrrrrr@{}}
\toprule
 & \multicolumn{8}{c}{YouCook2} & \multicolumn{8}{c}{ViTT} \\
\cmidrule{2-9}\cmidrule{10-17}
 & CIDEr & METEOR & SODA$_c$ & BLEU-4 & F1 & rec. & prec. & ev. & CIDEr & METEOR & SODA$_c$ & BLEU-4 & F1 & rec. & prec. & ev. \\
\midrule
supervised hierarchy & 100.63 & 15.98 & 14.87 & 8.91 & 40.87 & 40.89 & 40.85 & 7.88 & 60.21 & 11.00 & 17.15 & 1.02 & 51.45 & 52.46 & 50.48 & 7.50 \\
\quad + event rewards & 122.25 & 18.71 & 16.04 & 10.51 & 45.02 & 43.23 & 46.96 & 6.96 & 69.97 & 12.54 & 18.16 & 1.47 & 53.54 & 52.93 & 54.17 & 6.87 \\
full, distillation from midpoint & 139.86 & 19.88 & 16.66 & 11.96 & 45.71 & 41.03 & 51.59 & 5.92 & 77.49 & 13.54 & 18.75 & 1.88 & 53.21 & 50.66 & 56.04 & 6.28 \\
\midrule
rewards after consensus & 130.70 & 19.51 & 16.72 & 11.39 & 46.68 & 44.77 & 48.75 & 7.00 & 73.68 & 13.04 & 18.61 & 1.48 & 53.77 & 52.32 & 55.30 & 6.61 \\
full, from reward-trained weights & 135.29 & 19.82 & 16.25 & 11.31 & 45.50 & 41.20 & 50.81 & 6.04 & 75.14 & 13.27 & 18.41 & 1.70 & 53.46 & 51.67 & 55.38 & 6.50 \\
full, best rollout as target & 128.85 & 19.05 & 16.49 & 11.08 & 45.07 & 41.81 & 48.88 & 6.37 & 71.42 & 12.60 & 18.35 & 1.47 & 53.57 & 52.55 & 54.63 & 6.76 \\
full, frozen sampling policies & 131.04 & 19.20 & 16.49 & 11.31 & 45.25 & 42.17 & 48.82 & 6.47 & 73.92 & 12.89 & 18.93 & 1.55 & 53.88 & 52.37 & 55.49 & 6.58 \\
full, length-matched plans & 130.60 & 19.29 & 16.90 & 11.24 & 45.94 & 43.76 & 48.36 & 6.85 & 73.75 & 12.90 & 18.57 & 1.81 & 53.88 & 53.30 & 54.48 & 6.92 \\
\bottomrule
\end{tabular*}
\end{table*}

%% file: sections/requests.tex
\subsection{Subgoal Following}
\label{sec:requests}

\input{sections/tab_requests}

\begin{figure}[t]
\centering
\includegraphics[width=\columnwidth]{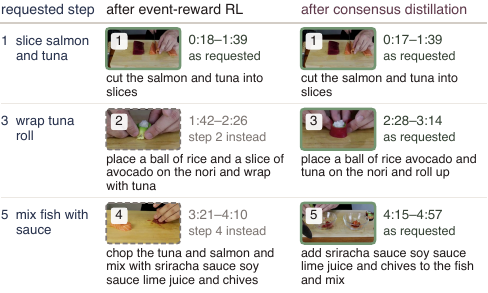}
\caption{A selected example. We request steps $1$, $3$, and $5$ from the 9B executor on the video in Figure~\ref{fig:overview}. Numbers identify the annotated step with the highest temporal IoU. Only the distilled executor locates steps $3$ and $5$.}
\label{fig:request}
\end{figure}

We give the 9B executor subgoals from one reference per validation video (Appendix~\ref{sec:fixed-specs}).

\paragraph{Requesting every other step.}
To mimic gaps in composed plans, we request odd and even steps in separate episodes. Requests omit step numbers and timestamps. The executor sees prior requests and predictions in its episode. We count a hit if the requested step has the highest positive IoU with the prediction (Table~\ref{tab:requests}, Figure~\ref{fig:request}).

On ViTT, steps share boundaries, so starting at the previous endpoint can lead to the skipped step (Appendix~\ref{sec:mechanism-gaps}). Accuracy is $44.41\%$ at the midpoint, $44.72\%$ with best-rollout targets and $75.82\%$ with composed targets. Fewer requests land on the skipped step ($33.79\%$ at the midpoint, $9.70\%$ after consensus distillation), accounting for most of the gain.

On YouCook2, consensus distillation raises accuracy from $75.64\%$ to $80.69\%$. On both datasets, composition outperforms the best-rollout model even with frozen sampling policies or length-matched plans. Reversing the order of RL and distillation lowers accuracy.

\paragraph{Changing the request.}
Does the executor skip one step regardless of the request? We fix each model's first turn and request step~$2$ or~$3$ in separate episodes. Among $1{,}024$ ViTT videos, the fraction where both predictions uniquely match the requested steps rises from $13.57\%$ with best-rollout targets to $54.00\%$ with composed targets (Figure~\ref{fig:subgoal-switch}).

\paragraph{Caption search.}
Can text search replace grounding? The one-level MBR-distilled model generates timestamped captions. Untuned Qwen3.5-9B selects one per request by text alone, and we return its interval. Taking the better of independent and ordered matching per dataset gives $69.49\%$ on YouCook2 and $57.47\%$ on ViTT. The executor trained on composed targets improves on these scores by $11.19$ and $18.34$ percentage points (Appendix~\ref{sec:request-details}).

\paragraph{Providing the full plan.}
We replace the planner's subgoals with the full reference plan, one request at a time. With the same distilled executor, YouCook2 F1 rises from $45.71$ to $53.16$ and CIDEr from $139.86$ to $158.58$. Scored against the reference supplying the plan, ViTT validation F1 rises from $52.81$ to $57.14$ and CIDEr from $74.05$ to $90.05$.

%% file: sections/tab_requests.tex
\begin{table}[t]
\centering
\caption{Requesting every other step on validation videos (\%). \emph{step} counts requests for which the target has the highest IoU with the prediction. \emph{prev.} counts errors assigned to the preceding step. Both use all requests as the denominator. \emph{loc.} averages the fraction of IoU thresholds reached for the requested interval. Caption search uses the one-level MBR baseline.}
\label{tab:requests}
\fontsize{7.6}{8.9}\selectfont
\setlength{\tabcolsep}{1.7pt}
\begin{tabular*}{\columnwidth}{@{\extracolsep{\fill}}lrrrrrr@{}}
\toprule
 & \multicolumn{3}{c}{YouCook2} & \multicolumn{3}{c}{ViTT} \\
\cmidrule(r{2pt}){2-4}\cmidrule(l{2pt}){5-7}
 & loc. & step & prev. & loc. & step & prev. \\
\midrule
caption search & 37.97 & 69.49 & -- & 37.27 & 57.47 & -- \\
\midrule
supervised hierarchy & 42.17 & 78.45 & 15.10 & 27.47 & 44.52 & 34.58 \\
\; + event rewards & 39.25 & 70.66 & 21.04 & 28.22 & 44.31 & 31.93 \\
\; midpoint weights & 41.94 & 75.64 & 17.61 & 28.14 & 44.41 & 33.79 \\
\; + consensus distillation & 45.82 & 80.69 & 10.66 & 50.19 & 75.82 & 9.70 \\
\midrule
rewards after consensus & 43.46 & 77.40 & 13.91 & 44.91 & 67.48 & 17.08 \\
best rollout as target & 42.94 & 76.03 & 16.24 & 28.69 & 44.72 & 32.52 \\
frozen sampling policies & 46.39 & 81.79 & 10.66 & 49.65 & 74.98 & 11.14 \\
length-matched plans & 44.69 & 79.10 & 13.19 & 47.02 & 71.59 & 14.32 \\
\bottomrule
\end{tabular*}
\end{table}

%% file: sections/related.tex
\section{Related Work}
\label{sec:related}

\paragraph{Dense video captioning.}
Prior work explores hierarchical representations~\citep{xu2019jeddi,wang2021echr}, parallel set prediction~\citep{wang2021pdvc}, and autoregressive generation of timestamps and sentences~\citep{zhu2022dvcseq,yang2023vid2seq,zhou2024streaming,ren2024timechat,huang2024vtimellm}. Recent approaches improve event detection or description through memory and retrieval~\citep{cm2_2024,kim2025hicm2,choi2026saliency,cacmi2026,sali4vid2025}, event queries~\citep{e2dvc2025,liu2025ddvc,baek2026stay}, and additional supervision~\citep{mccl,wu2024dibs,kim2026sail,paranjape2026cocoa}. Closest to our formulation are progressive clip selection~\citep{xiong2018move}, event and episode rewards~\citep{mun2019streamlined}, and sketching a paragraph before grounding it~\citep{deng2021sketch}. Our planner requests each step with a language subgoal, the executor generates its interval and caption, and both policies learn from the final score.

\paragraph{Hierarchical reinforcement learning.}
Options and goal-conditioned policies provide temporal abstraction in RL~\citep{sutton1999options,dayan1993feudal,vezhnevets2017feudal,bacon2017optioncritic,nachum2018hiro}. A controller can set goals for a video captioner~\citep{wang2018videohrl}, and language itself can represent high-level actions~\citep{jiang2019language,hu2019hierarchical}. For language agents, value functions over utterances~\citep{zhou2024archer} or subgoals and actions~\citep{peng2026hiper} guide credit assignment. In \method{}, the estimated advantage of the final decision in a turn also serves as a control variate for the preceding decisions. Motivated by work on coordination in language agents~\citep{lu2025pilotrl,liu2026coda}, we measure how well the executor follows a subgoal when the requested step departs from the natural sequence.

\paragraph{Learning from the model's own outputs.}
Sequence-level RL directly optimizes task metrics over sampled outputs~\citep{ranzato2016mixer,rennie2017scst}, and VidChain applies preference optimization over candidate answers for DVC sub-tasks~\citep{lee2025vidchain}. MBR decoding ranks whole samples by peer agreement~\citep{kumar2004mbr}. The winning sample can supervise a student~\citep{finkelstein2023mbrqe}, including over multiple rounds~\citep{lyu2026mbrdistill}. Several outputs can also be merged into a training parse tree~\citep{shayegh2024ensemble} or a pseudo-reference for RL rewards~\citep{jayalath2026cat}. On-policy distillation trains on student generations~\citep{agarwal2024onpolicy} with supervision from a privileged copy~\citep{zhao2026opsd,hubotter2026sdpo} or trajectories that agree with the majority~\citep{li2026uopsd,guo2026consensus}. We use agreement among executions to compose plans that train both policies.

%% file: sections/conclusion.tex
\section{Conclusion}
\label{sec:conclusion}

In dense video captioning, a single rollout usually mixes good and poor decisions. Planning and describing one step at a time helps \method{} tell them apart. Within a rollout, multi-turn hierarchical RL credits each subgoal, interval, and caption separately, so a good subgoal can be reinforced even when its caption is poor. Across rollouts, cross-level consensus distillation trains both policies on the steps that several rollouts support, which also helps the executor follow the subgoal when the plan skips steps. On YouCook2 and ViTT, \method{} surpasses existing methods in captioning and localization with two backbones. The ablations suggest that sampled descriptions teach a policy more through their parts than as a whole.

%% file: sections/implementation.tex
\section{Training and Evaluation Details}
\label{sec:impl}

\subsection{Backbones and Inputs}
\label{sec:hier-process-details}

As in STaRC~\citep{choi2026saliency}, we initialize T5-base from Vid2Seq weights~\citep{yang2023vid2seq} fine-tuned on each target dataset. These weights were released with VidChapters-7M~\citep{yang2023vidchapters}. They reflect pretraining on narrated videos and VidChapters-7M followed by this fine-tuning. For Qwen3.5-9B~\citep{qwen35card}, we keep the backbone frozen and train low-rank adapters~\citep{hu2022lora} of rank $64$.

\paragraph{Frames and transcript.}
Both backbones use public CLIP ViT-L/14 features~\citep{radford2021clip} at one frame per second. For T5, we uniformly subsample longer sequences to $100$ frames and zero-pad shorter ones. Both T5 decoders (planner and executor, Section~\ref{sec:sft-details}) attend to the $100$ vectors from the Vid2Seq visual encoder. Time tokens encode positions relative to the duration of the video or window, independently of frame padding (Appendix~\ref{sec:decoding}). The timestamped transcript has a limit of $10{,}000$ tokens.

For a video or window of $D$ seconds, we sample the frame features uniformly at the centers of $2\lceil D/2\rceil$ equal bins. The 9B model maps each successive pair $(a_i,b_i)$ to one embedding with a two-layer perceptron. Its input concatenates $a_i$, the within-pair change $b_i-a_i$, and the change $a_i-b_{i-1}$ across pairs (zero for the first pair). A five-minute video thus contributes $150$ frame embeddings. The training prompt, including the timestamped transcript, has at most $9{,}000$ tokens.

\paragraph{Boundary evidence.}
Two temporal transformers predict, for each second, whether a step starts, ends, or is in progress. Both read frame features and speech activity. The second also reads embeddings of transcript sentences. For the 9B model we obtain these embeddings from untuned Qwen3.5-9B. For T5 we use a separate Vid2Seq encoder fine-tuned on the other dataset, so that the detector's text features come from an encoder without target-dataset fine-tuning. We use the ViTT encoder for YouCook2 and vice versa.

We cross-fit each detector on five folds of the target training split. Each training video receives predictions from the detector trained on the other four folds. At evaluation we average the logits of all five. The T5 executor adds a learned combination of the detectors' log-probabilities to its time-token scores. The 9B prompt lists start and end times with confidences.

\paragraph{Visual keywords.}
The 9B prompt also lists words predicted from frame features for successive windows of about eight seconds. We omit empty lists and exact repeats of the preceding window's ordered list. For each dataset we train a classifier on words in the training captions, with the same cross-fitting as for the boundary detectors.

Every fold of the YouCook2 classifier also learns from captions generated for $1{,}987$ ViTT cooking videos outside YouCook2. Of these, $1{,}766$ come from the training split, including the $1{,}765$ used for transcript pretraining, and $221$ from validation. The language model generates these captions from timestamped narration, annotated intervals, and short tags. Each dataset uses its own classifier for prompts. Predictions from both classifiers on their respective training splits supervise the initial frame projection shared by the hierarchical and one-level 9B models (Appendix~\ref{sec:sft-details}). T5 uses neither classifier.

\paragraph{Evaluation data.}
A reference sequence contains all events in one annotation of a video. YouCook2 validation has $436$ videos with one reference sequence each. ViTT validation has $1{,}029$ videos with $2{,}487$ sequences, and ViTT test has $1{,}028$ videos with $2{,}471$ sequences. We score each freely decoded output separately against every reference sequence for that video (Appendix~\ref{sec:decoding}). The two experiments with supplied subgoals use one validation reference per video (Section~\ref{sec:requests}).

\paragraph{Overlap across datasets.}
Within each dataset, the official splits have disjoint video IDs. For 9B training we exclude the four ViTT training videos that also appear in YouCook2 validation. The shared visual training uses three YouCook2 training videos that also appear in ViTT, one in validation and two in test. To measure how including the two shared videos in the test set affects the reported scores, we hold predictions fixed and rescore the remaining $1{,}026$ ViTT test videos. On the $\times 100$ scale, each score of the 9B rows of Table~\ref{tab:main} on the test split changes by at most $0.04$.

The T5 boundary detector uses a transcript encoder fine-tuned on the other dataset. The ViTT training split contains four YouCook2 validation videos, and the YouCook2 training split contains two ViTT test videos. Rescoring without these videos gives a YouCook2 CIDEr of $97.66$ instead of $98.19$ and changes every other T5 score in Table~\ref{tab:main} by at most $0.05$.

\subsection{Subgoals}
\label{sec:fixed-specs}

We prompt frozen Qwen4-35B-A3B~\citep{qwen4card} to express each event's main action and object in two to four words (Figure~\ref{fig:prompt-subgoal}). One prompt contains a complete reference sequence of timestamps and captions in temporal order. For ViTT, where captions are short tags, we include the first $40$ words spoken during each event. The model generates all subgoals for the sequence in one response by greedy decoding.

The $9{,}075$ prompts cover all training and validation reference sequences of YouCook2 ($1{,}237$ and $436$) and ViTT ($4{,}915$ and $2{,}487$) before cross-dataset exclusions. For $17$ sequences, the response fails to supply a nonempty phrase of at most six words for every event. We then use the first three content words available in each caption of that sequence.

Training subgoals supervise the planner and condition the executor. In ordinary end-to-end evaluation the planner generates its own subgoals. Section~\ref{sec:requests} replaces the planner with validation subgoals in two experiments, one requesting odd and even steps separately and the other supplying the complete plan.

\subsection{Supervised Initialization}
\label{sec:sft-details}

Both backbones use the joint objective in Eq.~\eqref{eq:sft}, producing initial weights $\theta_{\mathrm{init}}$. T5-base uses separate decoders from the outset, whereas 9B shares an adapter until reward training.

\paragraph{T5-base.}
The policies share a transcript encoder and have separate decoders. The planner reads all preceding subgoals and events. The executor reads the preceding events and the current subgoal and predicts the interval and caption. The visual encoder stays fixed throughout, and we freeze the transcript encoder after supervised training. In supervised and reward training, we replace each YouCook2 video with a window with probability $0.5$.

We use Adam with learning rate $5\times10^{-5}$, label smoothing $0.1$, dropout $0.1$, and batches of $8$ videos. We sum the two policies' separate mean token losses. We train for $5$ epochs on ViTT and for the first $4$ epochs of an $8$-epoch schedule on YouCook2. Here and in T5 consensus distillation, the learning rate rises linearly over the first tenth of the schedule and then follows a cosine decay to zero.

\paragraph{9B transcript pretraining.}
We first train a single adapter for one epoch to generate timestamped captions from transcripts without subgoals. For $5{,}273$ VidChapters-7M videos from the subset of~\citet{ventura2025chapterllama}, the targets are the chapters. For $1{,}765$ ViTT training videos about cooking, Qwen4-35B-A3B writes timestamped steps from the transcript and annotated segments. We adjust the generated times to nearby boundaries predicted by the frame-based detector and include its boundary cues in the prompt. For these cooking videos we weight the time and stop losses by $0.3$.

\paragraph{9B visual training.}
We fit the frame projection to predict a confidence-weighted average of the input embeddings of visual keywords on the YouCook2 and ViTT training splits. We then train the projection and the pretrained adapter jointly for one epoch on these two splits with the subgoals and events of Eq.~\eqref{eq:sft}. The prompts retain frames and boundary cues but omit both the transcript and visual keywords.

\paragraph{9B dataset-specific training.}
From this shared initialization we train the projection and adapter for one epoch per dataset with AdamW, cosine decay, and batches of $4$ prompts. The learning rates are $10^{-4}$ for the adapter and $2\times10^{-4}$ for the projection. On YouCook2 we use $1{,}237$ windows and $1{,}235$ whole videos. Two full videos exceed the $9{,}000$-token limit with their targets. We omit visual keywords from $40\%$ of prompts. In one quarter of those prompts we also omit the transcript.

\paragraph{9B policy parameters.}
During supervised training one adapter reads the prompt and generates both subgoals and events. For reward training we make two copies of this adapter. The planner copy generates subgoals and $\mathtt{STOP}$. The executor copy generates both intervals and captions. Both policies see the full history. We freeze the frame projection and original prompt adapter, update the two copies during reward training and distillation, and keep both for inference.

\subsection{Training with Event Rewards}
\label{sec:hrl-details}

\paragraph{Schedule.}
Each iteration samples $8$ rollouts per input (a video or window) at temperature $0.5$ for $48$ inputs with T5 or $40$ with the 9B model. On YouCook2, $10$ of the $40$ inputs are windows. After fitting the critic alone, we run $160$ iterations with T5 and $60$ with the 9B model. Each iteration makes one policy update pass in minibatches of $4$ inputs. All tokens of a decision share its advantage. Proximal policy optimization (PPO) clips each token's probability ratio at the sampling temperature with range $0.2$.

We use Adam with learning rates $3\times10^{-5}$ (T5) and $5\times10^{-5}$ (9B) for the policies and $3\times10^{-4}$ for the critic. The T5 executor learns the weights on boundary evidence at $3\times10^{-3}$. A cosine schedule lowers the policy learning rates to $5\%$ over the second half of training. We average the PPO loss over the tokens in each minibatch, separately for each policy with T5 and jointly for both with the 9B model. For the 9B model, we also adapt the planner and executor learning rates separately, between one fifth and twice the scheduled rate, to target a Kullback--Leibler divergence of $0.008$ from the sampling policy. This target also decays in the second half.

\paragraph{Event rewards and caption similarity.}
We compute $\mathrm{loc}(I,I^\circ)$ in Eq.~\eqref{eq:pair} as the fraction of thresholds $\delta\in\{0.3,0.5,0.7,0.9\}$ for which $\mathrm{IoU}(I,I^\circ)\ge\delta$. Caption similarity gives equal weight to scaled METEOR~\citep{banerjee2005meteor} and CIDEr-D~\citep{vedantam2015cider},
\begin{equation}
\label{eq:sim}
\mathrm{sim}(y,y^\circ)=\tfrac12\min\Bigl(1,\frac{\mathrm{METEOR}(y,y^\circ)}{0.4}\Bigr)
+\tfrac12\,\frac{\min(10,\mathrm{CIDEr\text{-}D}(y,y^\circ))}{4}.
\end{equation}
We compute the CIDEr-D document frequencies on the training captions and keep them fixed. The similarity lies in $[0,1.75]$, so the weight of a matched pair is at most $1.375$.

\paragraph{Matched-event credit and control variate.}
Let $\mathcal M_K$ contain only the positive-weight pairs in the optimal matching of the completed rollout. For each $(k,j)\in\mathcal M_K$, let $\mathcal R_{kj}$ collect one similarity per caption matched to annotation $j$ in the other rollouts for the same video. Let $\mu$ average all matched similarities in the current batch, including $s_{kj}$. We smooth toward $\mu$ with weight $1.5$ and add a correction for the prefix $x=(h_k,g_k,I_k)$,
\[
  \widetilde\mu_{kj}=\frac{\sum_{s\in\mathcal R_{kj}}s+1.5\,\mu}{|\mathcal R_{kj}|+1.5},\qquad
  \widehat s_{kj}=\widetilde\mu_{kj}+d_\phi(x,j).
\]
If no other rollout matches $j$, the smoothed estimate is $\mu$. The correction head $d_\phi(x,j)$ reads the state before captioning, $\mathrm{loc}(I_k,I_j^\circ)$, and the agreement between predicted and reference subgoals. It also uses the peer mean and count, which we omit from the notation. We add the mean squared error $(\widehat s_{kj}-s_{kj})^2$ over matches to the critic loss with weight $0.1$. For Figures~\ref{fig:overview}b and~\ref{fig:credit}, we keep the reward-trained policies fixed and refit the critic on $16$ rollouts per video at temperature $1$.

\paragraph{Prefix values.}
The critic has three value heads in addition to the similarity correction head. Each predicts remaining return from the policy state and reference coverage just before a decision. The planning head covers both subgoals and $\mathtt{STOP}$. The interval head also reads the subgoal's word overlap with the annotated subgoal of the next step and its highest overlap with any remaining one. The caption value head also reads the interval length and its gain under matching by localization alone.

We assign $\widetilde r_k=r_k-C_k$ at the caption decision and zero immediate reward at planning and interval decisions. GAE runs through all three decision types without discounting, with $\lambda=0.8$ for T5 and $\lambda=1$ for the 9B model. We fit the value heads by squared error to the resulting $\lambda$-returns. For the 9B model each head predicts the difference from the mean remaining reward of the other rollouts at the same video time. We add this mean back.

\paragraph{Policy updates.}
Planning and localization use the resulting GAE advantages. For T5, intermediate values enter these estimates. For 9B, they cancel along a complete episode because $\lambda=1$. For caption updates, we rescale matched $C_k$ values so their standard deviation is $0.7$ times that of the interval advantages for T5 or the pooled planning and interval advantages for 9B. Unmatched captions receive zero advantage. We then divide all advantages by a standard deviation, taken over the tokens of each policy for T5 and over the planning and interval decisions for 9B, and clip them to $[-5,5]$.

\paragraph{Weight averaging.}
For T5, we average the policy weights at every $20$th iteration from $60$ through $160$. For the 9B model, each of three independent runs maintains an exponential moving average of the two adapters' low-rank factors with decay $0.9$. After iteration $30$ we replace the training weights by this average and resume optimization. At iteration $60$ we retain the moving average from each run. Their arithmetic mean gives the reward-trained weights $\theta_{\mathrm{rew}}$. Table~\ref{tab:seeds} reports the mean and standard error of the individual runs' scores.

\subsection{Cross-Level Consensus Distillation}
\label{sec:opd-details}

\paragraph{Student and sampling policies.}
Algorithm~\ref{alg:opd} describes the 9B model. The student $\theta$ and the sampling model $\bar\theta$ each contain a planner and an executor. For the 9B model, both start at the midpoint $\frac12(\theta_{\mathrm{init}}+\theta_{\mathrm{rew}})$ of the supervised and reward-trained policy weights, balancing diversity and accuracy (Section~\ref{sec:stages}, Appendix~\ref{sec:origin}). Averaging weights before and after RL can also mitigate forgetting~\citep{lin2024alignmenttax}. Distillation starts a new moving average at this midpoint.

\begin{algorithm}[t]
\caption{Cross-level consensus distillation for the 9B model}
\label{alg:opd}
\begin{algorithmic}[1]
\STATE {\bfseries Input} starting policy pair $\theta=(\theta_h,\theta_l)$, training videos, decay $\beta$
\STATE $\bar\theta\leftarrow\theta$
\FOR{each round}
\STATE draw a fresh batch of videos without replacement
\FOR{each video in the batch}
\STATE sample $N$ rollouts with $\bar\theta$ and retain complete, nonempty rollouts
\IF{at least four rollouts remain}
\FOR{each random subset of the retained rollouts, with indices $\mathcal T$}
\STATE find the candidate steps $\mathcal G$ and compute $V$ and $\bar M$ within the subset
\STATE find $P^\star$ by Eq.~\eqref{eq:plan} and combine the versions of its steps into $\tau^\star(\mathcal T)$
\ENDFOR
\ENDIF
\ENDFOR
\STATE update $\theta$ on the resulting targets by Eq.~\eqref{eq:opd} in minibatches
\STATE $\bar\theta\leftarrow\beta\bar\theta+(1-\beta)\theta$
\ENDFOR
\STATE {\bfseries return} $\bar\theta$
\end{algorithmic}
\end{algorithm}

\paragraph{Versions of a step.}
We use $K_{\max}=20$ and, except for length-matched plans, $c=1.3$ chosen on validation data. For each event, we look in every other rollout for events whose temporal IoU with it reaches $0.3$ and whose stemmed subgoal words have Dice overlap at least $0.3$ with its own, and take the one with the highest IoU. The event and those found are the versions $\mathcal E(u)$ of one step $u$. An event may be a version of several such steps. The candidate steps $\mathcal G$ are those found in at least two rollouts if any exist, and all steps otherwise.

For each planned step, the version with the highest $V$ supplies the interval $I^\star$. When the step has at most two versions, this version also supplies the caption and subgoal. With more versions, we take the caption with highest mean symmetrized similarity to the other captions and the subgoal phrase with highest mean Dice overlap with the others. Each of the others, with interval $I$, has weight $\mathrm{loc}(I,I^\star)$. Because $V$ uses the original captions, $Q$ scores a version before its wording is chosen. With the 9B midpoint policies, a plan keeps on average $6.56$ of $14.29$ best versions on YouCook2 and $6.38$ of $15.48$ on ViTT.\looseness=-1

\paragraph{9B training videos.}
Each run draws $45$ new videos per round for $48$ rounds, giving $2{,}160$ distinct videos. ViTT draws from its $4{,}911$ remaining training videos. The YouCook2 pool contains $1{,}237$ training videos and $1{,}189$ of the cooking videos used in transcript pretraining, whose generated captions also train the keyword classifier (Appendix~\ref{sec:hier-process-details}). We shuffle the pool and take the first $2{,}160$ videos that meet the prompt length limit. We construct targets from the rollouts alone. CIDEr-D uses fixed weights from training captions.

\paragraph{9B targets and updates.}
We sample $N=18$ rollouts per video at temperature $1$. We retain nonempty rollouts that stop by a planner decision or at the video boundary. We discard any rollout truncated by the token limit, even if it contains complete events. For each video with at least four retained rollouts we draw three subsets, each of size $13$ or the number retained if smaller. Each subset yields one target for both policies. An update uses every target for its five videos, normally $15$ complete episodes. We divide the summed losses of both policies by the minibatch's total target token count.

Each round comprises $9$ updates with AdamW at learning rate $5\times10^{-5}$ with cosine decay. We then update the moving average of the student with decay $\beta=0.9$. The full method uses this average for both sampling and evaluation. Its highest validation CIDEr occurs at the last round on both datasets. In the distillation ablations we use the student average at round $48$. With \emph{frozen sampling policies}, the sampler stays at the midpoint throughout. We continue to train the student and evaluate its moving average in both cases.

\paragraph{Best rollout as target.}
This ablation changes only how each of the three subsets supplies a target. Within each subset we score every rollout $\tau$ by $2\sum_{z\in\tau}V(z)/(c|\tau|+\bar M)$, where $|\tau|$ counts events. We take the highest-scoring rollout in its original order, without the support and timing constraints of composition (Appendix~\ref{sec:plan-proof}). Both policies learn from all three targets per video. The sampler follows the student moving average, as in the full method.

\paragraph{Length-matched plans.}
In each round we use bisection on $c$ to bring the mean plan length for the first subset of each video close to the mean rollout length averaged across those videos (Proposition~\ref{prop:plan}). We use the resulting cost for all three subsets. This adjustment applies only to training targets. At evaluation the planner chooses when to stop.

\paragraph{T5 sampling.}
The reward-trained policies generate all rollouts at temperature $1$ in a single round, without a moving average. We use whole training videos and windows cut to contain at least two complete annotated events without splitting an event. Each window has its own time origin and its own pool of rollouts. The annotations only keep window boundaries from splitting an event, and all target content comes from the rollouts.

For YouCook2 we sample $16$ rollouts for the whole video and $16$ for one window. Each pool gives six targets from subsets of eight rollouts. For ViTT we sample $16$ rollouts for the whole video and $8$ for each of two windows. Each pool gives four targets, from subsets of $12$ for the whole video and $6$ per window. These subset sizes assume all rollouts are valid. With fewer complete, nonempty rollouts, we take half (YouCook2) or three quarters (ViTT) of the retained pool, rounded down with a minimum of four. We omit pools with fewer than six valid rollouts.

\paragraph{T5 updates.}
Each epoch, each policy independently draws one complete target per video or window for its term in Eq.~\eqref{eq:opd}. The executor uses the history and subgoals of its own draw. We sum the two policies' separate mean token losses and smooth each time target with a Gaussian of standard deviation one bin. We train for $3$ epochs with Adam at learning rate $3\times10^{-5}$, dropout $0.1$, and batch size $8$, retaining the final weights.

\paragraph{T5 starting weights.}
The default run starts from the reward-trained weights for both sampling and learning. Starting both at the midpoint instead gives validation CIDEr and F1 of $100.19$ and $39.81$ on YouCook2 (against $98.19$ and $40.00$), and $62.15$ and $50.69$ on ViTT (against $62.34$ and $50.84$).

\subsection{One-Level Baselines}
\label{sec:one-level}

The one-level policies of Table~\ref{tab:main} use frozen Qwen3.5-9B with one rank-$64$ adapter. We use the same videos and inputs as for the hierarchy during supervised initialization, training the model to predict timestamped captions directly without subgoals. As in the hierarchy, RL and distillation update a copy of this adapter, and the original keeps reading the prompt.

\paragraph{RL on whole outputs.}
The iteration count, videos per iteration, samples per video, optimizer, and clipping match the 9B settings of Appendix~\ref{sec:hrl-details}. Each of the $8$ outputs for a video receives the normalized score $(S_K-\mu_S)/\sigma_S$ as the advantage of all its tokens~\citep{shao2024deepseekmath}, where $\mu_S$ and $\sigma_S$ are the mean and standard deviation of those eight scores.

\paragraph{Sequence-level minimum Bayes risk distillation.}
The student and a fixed teacher both start from the final moving average of the one-level RL run. The teacher samples $18$ outputs per video at temperature $1$. As in Algorithm~\ref{alg:opd}, we require at least four complete, nonempty outputs. We average each retained output's score $S_K$ against the other retained outputs as reference sequences ($17$ when all qualify). The student minimizes cross-entropy on the single output with the highest average. We use the same videos, update schedule, and moving average rule for the student as in 9B consensus distillation, and evaluate the student after round $48$. On validation data, round $32$ is $0.40$ CIDEr higher on YouCook2 and $0.01$ on $622$ ViTT videos.\looseness=-1

\paragraph{Runs and starting weights.}
The two one-level rows in Table~\ref{tab:main} use the same RL run (seed $1$), evaluated before and after MBR distillation. For the hierarchy, averaging the reward-trained weights over three runs raises validation CIDEr from a mean of $118.27$ for the individual runs to $122.25$ on YouCook2 and from $66.95$ to $69.97$ on ViTT (Tables~\ref{tab:seeds} and~\ref{tab:ablations}). Consensus distillation starts at the midpoint of the averaged and supervised weights and updates the sampling policies each round. Table~\ref{tab:ablations} varies the starting weights, sampler, and target construction separately.

\subsection{Decoding and Compute}
\label{sec:decoding}

\paragraph{9B stopping and timestamps.}
We decode greedily at inference. During sampling and inference the 9B model writes whole seconds with nondecreasing start times and a positive duration for each event. When generating its own plan, the model stops automatically after a caption whose interval reaches the video duration rounded to seconds. Forced termination contributes no sampled stop decision. Otherwise the planner decides whether to continue. At inference we keep only complete events if generation reaches the $440$-token limit. For supplied plans we disable automatic stopping at the video boundary and allow up to $800$ tokens including the supplied subgoals (Appendix~\ref{sec:request-details}).

For both the hierarchy and the one-level baselines, we convert each generated interval $[s,e]$ to $[\max(0,s-0.01), e+0.01]$ in seconds. This convention applies to reward scoring, agreement between rollouts, and evaluation, including the validation diagnostics and supplied subgoals. For evaluation we also cap the end at the video duration. Whole-second timestamps often give IoU exactly equal to a threshold. The margin reduces such ties. It can raise or lower IoU.

\paragraph{T5 decoding.}
We use beam search with $4$ beams over complete episodes and rank them by mean log-probability per token. T5 generates up to $20$ events, with at most $23$ content tokens per subgoal and $60$ per caption. Once the accumulated timestamps and captions exceed $251$ tokens, beam search starts no further turn. Sampling stops at $251$ or more. For input duration $D$, T5 encodes time $t$ as one of $100$ bins, $b=\lfloor99t/D\rfloor$. Bin $b$ decodes to $\min(D,(b+0.5)D/99)$. For final beam predictions we replace $b$ by the probability-weighted mean of the chosen index and up to two neighbors on either side. A first event starting in bin zero begins at time zero, and an event ending in the last bin ends at $D$.

\paragraph{Evaluation and aggregation.}
We follow the dense captioning evaluation of~\citet{choi2026saliency}. Each video--reference pair has equal weight, so a ViTT video contributes once per independent reference sequence. For each threshold $\delta\in\{0.3,0.5,0.7,0.9\}$ we pair each prediction with every annotated event at $\mathrm{IoU}\ge\delta$ for caption scoring. A prediction with no match receives zero credit. We average caption scores over video--reference pairs and thresholds. SODA$_c$ separately evaluates the ordered sequences.

Localization uses $\mathrm{IoU}>\delta$. Precision is the fraction of predictions overlapping at least one annotated event above $\delta$, and recall is the fraction of annotated events covered by at least one such prediction. We first average precision and recall separately over video--reference pairs at each $\delta$, then compute their harmonic mean. We report the averages of these three quantities across thresholds. Training uses $\mathrm{IoU}\ge\delta$ in Eq.~\eqref{eq:pair} and ordered one-to-one matching in Eq.~\eqref{eq:reward}.

\paragraph{Compute.}
On one GPU with $96$\,GB of memory, a run of the 9B model with event rewards takes about $1.5$ hours on YouCook2 and $1.2$ hours on ViTT, and consensus distillation takes $1.9$ and $1.5$ hours.

\subsection{Scope}
Both datasets consist of instructional videos with speech, in which the steps follow a recipe or a procedure. The agreement of rollouts is informative when a video supports one common account of its steps.

%% file: sections/proofs.tex
\section{Theoretical Analysis}
\label{sec:proofs}

\subsection{Decision Credit and Score Variation}
\label{sec:credit-proof}

\begin{proof}[Proof of Proposition~\ref{prop:credit}]
Fix the video, transcript, and annotation. The number of turns and the number of tokens in each decision are bounded. When generation must end, for example at the turn cap, we include a forced stop with probability one. The executor factor in Eq.~\eqref{eq:factor} splits as
\[
\pi^l_{\theta_l}(e_k\mid h_k,g_k)
=\pi^I_{\theta_l}(I_k\mid h_k,g_k)\,
 \pi^y_{\theta_l}(y_k\mid h_k,g_k,I_k).
\]
Thus each episode has $K+1$ planner decisions and $2K$ executor decisions. For any path that terminates before the common bound $T$ on the number of decisions, we append deterministic actions, each with probability one, until its length is $T$.

Let $\mathcal F_t$ record the first $t$ decisions, with $\mathcal F_0$ containing just the fixed data. Put $B_t=\mathbb E[S_K\mid\mathcal F_t]$. By Eq.~\eqref{eq:adv},
\[
A_t=B_t-B_{t-1},\qquad \mathbb E[A_t\mid\mathcal F_{t-1}]=0.
\]
At a sampled stop, $B_t=S_{k-1}$, whereas $B_{t-1}$ averages over stopping and continuing. A forced stop and all padding have zero advantage. For a turn that generates an event, summing its three increments gives
\[
 A^g_k+A^I_k+A^y_k
 =\mathbb E[S_K\mid h_k,g_k,e_k]-\mathbb E[S_K\mid h_k],
\]
where the superscripts mark the subgoal, interval, and caption decisions. Over the whole episode the sum is $B_T-B_0=S_K-J$. For $s<t$, $A_s$ is known at $t-1$, so $\mathbb E[A_s A_t]=\mathbb E[A_s\,\mathbb E[A_t\mid\mathcal F_{t-1}]]=0$. Squaring the sum and taking expectations proves the variance identity.

Finally let $U_t=\nabla_\theta\log\pi_\theta(a_t\mid x_t)$. On the finite tree, differentiability and fixed support give
\[
\nabla_\theta J=\mathbb E\Bigl[S_K\sum_{t=1}^T U_t\Bigr],\qquad
\mathbb E[U_t\mid\mathcal F_{t-1}]=\sum_a\nabla_\theta\pi_\theta(a\mid x_t)=0.
\]
Since $U_t$ is known at time $t$, $\mathbb E[S_K U_t]=\mathbb E[B_t U_t]$. Subtracting $\mathbb E[B_{t-1}U_t]=0$ leaves $\mathbb E[A_t U_t]$. Summing gives Eq.~\eqref{eq:pg}.
\end{proof}

\paragraph{Caption credit under the final matching.}
Let $\mathcal M_K$ be the final optimal matching and write $\ell_{kj}=\mathrm{loc}(I_k,I_j^\circ)$. Since $C_k=0$ for unmatched captions, Eqs.~\eqref{eq:reward} and~\eqref{eq:pair} give
\[
 \sum_{k=1}^K (r_k-C_k)
 =S_K-\sum_{k=1}^K C_k
 =\sum_{(k,j)\in\mathcal M_K}\frac{\ell_{kj}}{K+M}\bigl(1+\widehat s_{kj}\bigr).
\]
Thus subtracting the unscaled $C_k$ replaces each observed similarity by its prediction under the realized matching. This identity holds even when later events displace earlier matches.

\paragraph{Caption credit as a control variate.}
Suppose that the wording of a caption affects neither later decisions nor the matching, and that $\widehat s_{kj}=\mathbb E[s_{kj}\mid x]$ for the prefix $x=(h_k,g_k,I_k)$. Let $\zeta$ collect all subgoals, intervals, and the stopping decision of a rollout. Then $\zeta$ determines $K$ and $\mathcal M_K$, and given $\zeta$ the captions are independent with $\mathbb E[s_{kj}\mid\zeta]=\widehat s_{kj}$. Each credit thus has zero mean given $\zeta$ and, by iterated expectation, given any prefix before its caption. Three consequences follow.

First, the credit is an unbiased estimate of the advantage of the caption,
\[
 \mathbb E[C_k\mid x,y_k]
 =\sum_{j=1}^M\mathbb E\Bigl[\frac{\ell_{kj}\,\mathbf 1[(k,j)\in\mathcal M_K]}{K+M}\,\Big|\,x\Bigr]\bigl(s_{kj}-\widehat s_{kj}\bigr)
 =A^y_k,
\]
because no other term of $S_K$ depends on $y_k$. If $x$ already fixes $K$ and the match of event $k$, then $C_k=A^y_k$. Second, the credits still to come have zero mean before and after every planning or localization decision, so subtracting them leaves its expected return and its advantage unchanged. Third, $S_K-\sum_k C_k$ is a function of $\zeta$ by the identity above, while the credits are independent with zero mean given $\zeta$. Hence
\[
 \operatorname{Var}\Bigl(\sum_{k}(r_k-C_k)\Bigr)
 =\operatorname{Var}(S_K)-\mathbb E\sum_{k}C_k^2,
 \qquad
 \mathbb E\sum_k C_k^2\ge\mathbb E\sum_k(A^y_k)^2,
\]
where the inequality is Jensen's. In practice, prediction errors in $\widehat s_{kj}$ or effects of wording on later decisions or matching can violate these conditions.

\subsection{Event Rewards}
\label{sec:reward-proof}

\begin{proposition}[Marginal value of an event]
\label{prop:reward}
For $\Delta W_k=W_k-W_{k-1}$, the event reward in Eq.~\eqref{eq:reward} satisfies $r_k=(2\Delta W_k-S_{k-1})/(k+M)$, and the rewards sum to $S_K$.
\end{proposition}

\begin{proof}[Proof of Proposition~\ref{prop:reward}]
We can leave event $k$ unmatched, so $\Delta W_k\ge 0$. The identity $2W_{k-1}=(k-1+M)S_{k-1}$ holds even at $k=1$ since $W_0=S_0=0$. Substituting it into Eq.~\eqref{eq:reward} gives
\[
(k+M)r_k=2W_k-(k+M)S_{k-1}=2\Delta W_k-S_{k-1}.
\]
Summing $r_k=S_k-S_{k-1}$ over $k=1,\ldots,K$ gives $S_K-S_0=S_K$.
\end{proof}

An event earns positive reward exactly when $\Delta W_k>S_{k-1}/2$. This threshold resembles the half-score threshold for F-measure classification~\citep{lipton2014thresholding}. Here the gain accounts for rematching. Let $W_{k,j}$ be the optimal matching weight between the first $k$ predictions and the first $j$ reference events, with $W_{k,0}=W_{0,j}=0$ and $W_{k,M}=W_k$. If the new event matches annotation $j$, the earlier events can use only annotations before $j$. Comparing all such matches with leaving the new event unmatched gives
\[
\Delta W_k=\max\Bigl(\{0\}\cup
\bigl\{w(e_k,e_j^\circ)-(W_{k-1,M}-W_{k-1,j-1}):1\le j\le M\bigr\}\Bigr).
\]
The subtracted term is the weight earlier events must give up to make annotation $j$ available. If the new event leaves the maximum matching weight unchanged, its reward is $-S_{k-1}/(k+M)$, which is negative whenever $S_{k-1}>0$.

\paragraph{Relation to the terminal objective.}
Start with zero reward for generating each event and $S_K$ for stopping. Give a live prefix with $k$ events potential $S_k$ and the absorbing state potential zero. Adding the change in potential to each reward~\citep{ng1999shaping} yields turn reward $r_k=S_k-S_{k-1}$ for event $k$ and $S_K-S_K=0$ for stopping. With no discount, the return from the start of turn $k$ is $G_k=S_K-S_{k-1}$, including on the turn that stops. Because $h_k$ determines $S_{k-1}$, replacing $S_K$ by $G_k$ lowers both expectations in Eq.~\eqref{eq:adv} equally and leaves $A_t$ unchanged. A sampled stop at turn $k$ gives $S_K=S_{k-1}$, so the advantage of $\mathtt{STOP}$ is $S_{k-1}-\mathbb E[S_K\mid h_k]$.

\subsection{Agreement Across Rollouts}
\label{sec:agreement-proof}

\begin{proposition}[Expected agreement]
\label{prop:agreement}
Fix the input and sampling policies. Let $\mu(z)$ and $\sigma^2(z)$ denote the mean and variance of $m(z,\tau)$ for an independent rollout conditioned on being complete and nonempty. From $N$ independent draws, retain the indices $\mathcal I$ of all such rollouts. Whenever at least two rollouts remain, let $2\le n\le|\mathcal I|$ depend only on $|\mathcal I|$ and sample $\mathcal T$ uniformly among the size-$n$ subsets of $\mathcal I$. For $i\in\mathcal T$, fix $z$ using only $\tau^i$. Conditional on $\mathcal I,\mathcal T,\tau^i$, the score $V(z)$ in Eq.~\eqref{eq:value} has mean $\mu(z)$ and variance $\sigma^2(z)/(n-1)$.
\end{proposition}

\begin{proof}[Proof of Proposition~\ref{prop:agreement}]
Fix the video and the sampling policies. Write
\[
 m(z,\tau)=\max\Bigl(\{0\}\cup
 \bigl\{\tfrac12\bigl(w(z,z')+w(z',z)\bigr):z'\in\tau\bigr\}\Bigr).
\]
Each match lies in $[0,1.375]$ by Appendix~\ref{sec:hrl-details}. Membership in $\mathcal I$ depends on each draw separately. Conditional on $\mathcal I$, retained rollouts are therefore independent draws from the conditional distribution above. Selecting indices uniformly and conditioning on the source $\tau^i$ fixes $z$ while leaving the other $n-1$ selected rollouts independent with this same law. Averaging the corresponding matches in Eq.~\eqref{eq:value} preserves their mean $\mu(z)$ and divides their variance $\sigma^2(z)$ by $n-1$.
\end{proof}

\paragraph{Agreement and matches to annotations.}
For a reference sequence $R$ drawn from a fixed distribution over human annotations of this video, let $a(z)=\mathbb E_R[\max_{e^\circ\in R}w(z,e^\circ)]$ use the directed weight in Eq.~\eqref{eq:pair}. The squared error relative to this target separates into
\[
\mathbb E\bigl[(V(z)-a(z))^2\mid\mathcal I,\mathcal T,\tau^i\bigr]
=\frac{\sigma^2(z)}{n-1}+\bigl(\mu(z)-a(z)\bigr)^2 .
\]
More independent rollouts reduce the variance term. The second captures differences between generated events and annotations and between the two scoring rules.

\paragraph{Variation across subsets of a fixed pool.}
For a pool $\mathcal B$ of $B=|\mathcal B|>2$ retained rollouts, fix source $i$ and draw a uniform subset of size $2\le n\le B$ containing $i$. Let $V_{\mathcal B}(z)$ be the full-pool score and $s^2$ the sample variance of the $B-1$ peer matches, with divisor $B-2$. Then
\[
\mathbb E[V(z)\mid\mathcal B,i\in\mathcal T]=V_{\mathcal B}(z),\qquad
\operatorname{Var}(V(z)\mid\mathcal B,i\in\mathcal T)
=\left(1-\frac{n-1}{B-1}\right)\frac{s^2}{n-1}.
\]
For each peer $j\ne i$ set $d_j=m(z,\tau^j)-V_{\mathcal B}(z)$. Each peer is included with probability $p=(n-1)/(B-1)$ and each distinct pair with probability $q=p(n-2)/(B-2)$. Since $\sum_{j\ne i} d_j=0$, the sampled sum has mean zero and second moment $(p-q)\sum_{j\ne i} d_j^2$. Dividing by $(n-1)^2$ gives the stated variance. Subsampling thus preserves mean support for a fixed event, while the version with the highest $V$ and the resulting plan can vary across subsets.

\subsection{Optimal Plan and Step Cost}
\label{sec:plan-proof}

\begin{proposition}[Optimal plan and step cost]
\label{prop:plan}
For a nonempty set $\mathcal G$ of candidate steps with fixed scores and intervals, dynamic programming maximizes Eq.~\eqref{eq:plan} in $O(K_{\max}|\mathcal G|^2)$ time. With $\bar M$ fixed and $\max_u Q(u)>0$, optimal length is nonincreasing in $c$.
\end{proposition}

Fix a nonempty set $\mathcal G$ of candidate steps with positive interval durations and $\bar M>0$. Write $u\prec v$ if $v$ starts strictly later than $u$ and their overlap is less than a quarter of the shorter duration. Feasible plans are paths $u_1\prec\cdots\prec u_K$ with $1\le K\le K_{\max}$. Define
\begin{equation}
\label{eq:dp}
D_1(u)=Q(u),\qquad D_K(u)=Q(u)+\max_{v\prec u}D_{K-1}(v)
\quad(2\le K\le K_{\max}),
\end{equation}
with an empty maximum equal to $-\infty$.

\begin{proof}[Proof of Proposition~\ref{prop:plan}]
Starts strictly increase along every path. Appending $u$ to a path ending in $v\prec u$ therefore preserves feasibility up to the length cap. By induction, $D_K(u)$ is the largest total value of any length-$K$ path ending at $u$. Its denominator in Eq.~\eqref{eq:plan} depends only on $K$. Maximizing $2D_K(u)/(cK+\bar M)$ over feasible lengths and final candidates, then tracing predecessors, recovers an optimal plan. Each length requires at most $|\mathcal G|^2$ comparisons.

Write $F_c^\star=F_c(P^\star)$ and $\lambda_c=cF_c^\star/2$. Multiplying $F_c(P)\le F_c^\star$ by the positive denominator gives
\[
 \sum_{u\in P}\bigl(Q(u)-\lambda_c\bigr)\le \bar M F_c^\star/2,
\]
with equality precisely for optimal plans. For each plan of positive total value, $cF_c(P)/2$ is strictly increasing in $c$ since $\bar M>0$. If any such plan exists, the maximum $\lambda_c$ over these plans is also strictly increasing. For $c_1<c_2$, let $P_i$ be any optimizer at $c_i$. Comparing each optimizer to the other under its own penalty and adding gives
\[
(\lambda_{c_2}-\lambda_{c_1})(|P_1|-|P_2|)\ge 0.
\]
Hence $|P_2|\le |P_1|$.
\end{proof}

\paragraph{Support required by an optimal plan.}
Deleting an interior step preserves compatibility. If $u\prec v\prec u'$, then $u$ ends before the first quarter of $v$ is over and $u'$ starts after its third quarter. Thus $u$ and $u'$ are disjoint. By Eq.~\eqref{eq:plan}, a feasible insertion of $u$ improves $P$ exactly when $2Q(u)>cF_c(P)$. Removing a step with $Q(u)<\lambda_c$ would strictly increase the penalized sum, contradicting optimality. For a singleton, the inequality $Q(u)\ge\lambda_c$ follows directly from $\bar M>0$. Across fixed sets of candidates, mean optimal length is a nonincreasing step function of $c$ if ties for zero-value plans are resolved consistently. Bisection can thus target a desired mean even if no cost attains it exactly.

\paragraph{Comparison with a single rollout.}
Let $z_1,\ldots,z_L$ be the events of a nonempty rollout $\tau^i$, $i\in\mathcal T$, with score $b=2\sum_{k=1}^L V(z_k)/(cL+\bar M)$. Let $u_k$ be the step whose versions are found from $z_k$, indexed by its source rollout and position. A feasible plan $P$ retains indices $\mathcal R=\{k:u_k\in P\}$ and adds steps $\mathcal U=P\setminus\{u_1,\ldots,u_L\}$. Set $t_b=cb/2$. Then
\[
 \frac{c|P|+\bar M}{2}\bigl(F_c(P)-b\bigr)
 =\sum_{k\in\mathcal R}\bigl(Q(u_k)-V(z_k)\bigr)
 +\sum_{u\in\mathcal U}\bigl(Q(u)-t_b\bigr)
 +\sum_{k\notin\mathcal R}\bigl(t_b-V(z_k)\bigr).
\]
This follows by substituting $\bar M b/2=\sum_k(V(z_k)-t_b)$ and collecting the retained, added, and omitted steps. Each retained step contributes a nonnegative gain since $z_k\in\mathcal E(u_k)$. If $(u_1,\ldots,u_L)\in\mathcal P$, taking this plan makes the last two sums zero. Thus $F_c(P^\star)\ge b$, strictly if some $u_k$ has a version with higher agreement than $z_k$. An omitted event with $V(z_k)>t_b$ contributes negatively. The comparison concerns agreement before the wording is chosen. Section~\ref{sec:targets} evaluates the resulting episodes against human annotations.

%% file: sections/more_results.tex
\section{Additional Results}
\label{sec:more}

\subsection{Runs with Different Seeds}
\label{sec:seeds}

For the one-level baselines in Table~\ref{tab:seeds}, we train from the same supervised weights with RL seeds $1$, $2$, and $3$. We then distill each policy with MBR using its RL seed. For T5-base, we repeat all stages with seeds $43$ and $44$. The original run in Table~\ref{tab:main} uses the final distillation weights and seed $42$ for all stages except supervised training on ViTT (seed $7$).

For each 9B hierarchy in the upper block, we vary only the seed of the final stage ($1$, $2$, or $3$). The three distillation runs share one midpoint. In the reverse order (distilling first, then training with event rewards), the three RL runs share one distilled checkpoint. Tables~\ref{tab:main} and~\ref{tab:ablations} use distillation seed $1$ for the full 9B model.

For the 9B distillation ablations, we use the final moving average at round $48$. In the two rows of Table~\ref{tab:ablations} that end with event rewards, we average the three sets of \emph{weights} before decoding. For the reward-trained hierarchy, this raises F1 from $44.31$ to $45.02$ on YouCook2 and from $52.64$ to $53.54$ on ViTT.

Comparing the means of the individual runs, the full model improves on the reward-trained hierarchy by $21.57$ CIDEr and $1.14$ F1 on YouCook2 and by $9.69$ CIDEr and $0.64$ F1 on ViTT. The $95\%$ intervals for these differences exclude zero. We use $4{,}000$ paired bootstrap samples of videos, drawing all references of a video together. Within each draw, we score each run, average the three scores for each configuration, and take their difference. The intervals measure variation over videos with the runs fixed.

\paragraph{Learned correction.}
To isolate the effect of $d_\phi$, we repeat event-reward RL with the smoothed mean alone as the caption similarity estimate, keeping all three value heads. With seed $1$, the correction yields higher CIDEr and slightly lower F1 on both datasets (Table~\ref{tab:seeds}, lower block).

\input{sections/tab_seeds}

\subsection{Order of Rewards and Consensus}
\label{sec:order}

In the reverse order, we distill from the initial policies, then train with event rewards and average the resulting weights across three runs. In the default order, we first train with event rewards, then distill from the midpoint (Table~\ref{tab:ablations}). Ending with rewards favors coverage, with higher recall and F1 on both datasets. Ending with consensus yields higher precision, $9.16$ more CIDEr points on YouCook2 and $3.81$ more on ViTT, and higher request accuracy (Section~\ref{sec:requests}).

\subsection{Results with T5-base}
\label{sec:t5-steps}

Table~\ref{tab:t5-stages} follows the T5-base captioner through its training. Event rewards raise F1 from $36.71$ to $40.45$ on YouCook2 and from $49.13$ to $50.06$ on ViTT. With greedy decoding, consensus distillation raises METEOR, SODA$_c$, and BLEU-4 together with CIDEr. With the final decoding, CIDEr is $96.28$ after event rewards and $98.19$ after consensus distillation on YouCook2 (the latter is the T5 value of Figure~\ref{fig:overview}d), and $60.19$ and $62.34$ on ViTT.

\input{sections/tab_t5}

\subsection{Rollouts and Composed Episodes}
\label{sec:origin}

\paragraph{Coverage and agreement.}
We sample $16$ rollouts per validation video at temperature $1$ from the reward-trained 9B policies. Figure~\ref{fig:consensus}a counts each event in each human reference once. An event is covered if any predicted interval reaches IoU $0.5$ with it. For each $n$ we average coverage over all subsets of $n$ rollouts.

Figure~\ref{fig:consensus}b instead counts predicted events. For each prediction we record whether it reaches IoU $0.5$ with any event in each reference, then average the indicators across that video's references. We group predictions by deciles of $V$ across the dataset and average within each group. With deciles fixed, we form percentile bands from $1{,}000$ video bootstrap samples.

\paragraph{Target scores and sources.}
For Figure~\ref{fig:consensus}c,d, we use the first $4$, $8$, or $16$ rollouts per video and recompute agreement within each set. We either select the best whole rollout (Appendix~\ref{sec:opd-details}) or compose an episode, using $c=1.3$ for both. The single-rollout baseline averages six dataset scores, one for each of the first six sample positions. Greedy decoding uses the same reward-trained policies.

For $16$ rollouts the mean plan lengths are $6.47$ steps on YouCook2 and $6.53$ on ViTT. For each plan, we find the smallest set of rollouts containing all its selected intervals. We count exact interval matches regardless of wording. This requires $3.61$ and $3.30$ rollouts on average on YouCook2 and ViTT. One rollout covers all intervals in $0.46\%$ of YouCook2 plans and $2.04\%$ of ViTT plans.

\paragraph{Agreement of complete rollouts.}
We compare the first eight rollouts per video before and after RL. Within each video we average $S_K$ over ordered pairs of distinct rollouts or over all rollout--reference pairs, then average equally across videos. On YouCook2, event-reward RL raises the mean from $0.25$ to $0.72$ with the other rollouts as references and from $0.24$ to $0.35$ with human references. Section~\ref{sec:stages} reports ViTT.

\paragraph{Starting policies.}
The first round of consensus distillation shows how the starting weights shape the rollouts. For every start, the policies sample $18$ rollouts for each of the same $45$ training videos. When they start from the midpoint of the weights before and after event rewards, the sampled events have an average agreement of $0.47$ on YouCook2 and $0.44$ on ViTT. These values lie between those of the initial policies, $0.24$ and $0.28$, and those of the reward-trained policies, $0.71$ and $0.64$. On the validation splits, the midpoint with greedy decoding reaches a CIDEr of $118.65$, a METEOR of $18.01$, a SODA$_c$ of $16.00$, a BLEU-4 of $10.56$, and an F1 of $44.15$ on YouCook2. On ViTT, these scores are $68.30$, $12.16$, $18.18$, $1.43$, and $53.33$.\looseness=-1

\subsection{Agreement Between Annotators}
\label{sec:annotators}

For each of the $2{,}366$ reference sequences on ViTT validation videos with multiple references, we draw one of the other references for that video uniformly and treat it as the prediction. Averaging over three such draws per reference gives $42.81$ CIDEr, $8.97$ METEOR, $12.80$ SODA$_c$, and $49.10$ F1. This comparison uses only videos with multiple references. Table~\ref{tab:ablations} uses the full validation split.

\subsection{Subgoal Requests and Caption Search}
\label{sec:request-details}

\paragraph{Requests and references.}
The request test uses $3{,}350$ steps on YouCook2 and $7{,}278$ on ViTT. All methods use the same subgoals (Appendix~\ref{sec:fixed-specs}). We select one ViTT reference per video. In validation file order, we take every fourth reference starting with the first, covering $622$ videos, then take the first reference for each remaining video. For the full-plan comparison, the same reference supplies the subgoals and scores both outputs.

An external sequence of requests replaces the planner. We reset history between the odd and even sequences. For the complete plan we issue all requests in order in one episode. The executor receives the video input, prior requests and predictions, and the current subgoal. Even if a prediction reaches the end of the video, we continue until the last request or the $800$-token limit.\looseness=-1

\paragraph{Scoring.}
All requests have equal weight. We measure whether the prediction falls on the requested step (\emph{step}), whether it falls on the preceding step instead (\emph{prev.}), and how well it localizes the requested interval (\emph{loc.}). For \emph{step}, a positive tie for highest IoU counts as a hit. For \emph{prev.}, an error counts if the earliest step with maximum positive IoU immediately precedes the requested one in the reference. The first step contributes zero to \emph{prev.} but remains in the denominator. The localization score \emph{loc.} is the fraction of thresholds in Eq.~\eqref{eq:pair} reached for the requested interval. Missing answers and predictions with no overlap score zero. We report \emph{prev.} for the sequential executor test.

\paragraph{Text matching.}
For each request, the untuned language model reads the list of captions, each labeled with a letter. We normalize the probabilities of the candidate letters and take the geometric mean of each caption's probabilities under the original and reversed list orders. Independent matching permits reuse of a caption. Ordered matching considers all requests for the video together and maximizes the sum of scores over order-preserving one-to-one pairs. Unmatched requests score zero. Table~\ref{tab:requests} reports both metrics for the strategy with higher step accuracy on each dataset.

\subsection{Paired Differences}
\label{sec:pairs}

Table~\ref{tab:pairs} compares captioners on the same videos. The two main comparison blocks pair the models in Table~\ref{tab:main} with STaRC~\citep{choi2026saliency} or with the one-level baselines. We generate the STaRC predictions with the released model for each dataset and score them under our evaluation. On ViTT they reach a METEOR of $10.46$, an F1 of $44.68$, a recall of $40.46$, and a precision of $49.91$. The ablation blocks compare the configurations in Table~\ref{tab:ablations}. We resample videos with replacement, keeping the models paired and all references for each video together. We report the $2.5$th and $97.5$th percentiles of each score difference across $4{,}000$ draws.

\input{sections/tab_pairs}

%% file: sections/tab_seeds.tex
\begin{table*}[!ht]
\centering
\caption{Validation scores ($\times100$). We use Qwen3.5-9B unless marked T5-base. The upper block reports means and standard errors over three seeds. The lower block compares runs with seed $1$ before distillation. The \emph{shared advantage} control averages the three advantages per event, weighting each by its active token count, and leaves the $\mathtt{STOP}$ advantage unchanged.}
\label{tab:seeds}
\footnotesize
\setlength{\tabcolsep}{2pt}
\begin{tabular*}{\textwidth}{@{\extracolsep{\fill}}lccccccc@{}}
\toprule
 & CIDEr & METEOR & SODA$_c$ & BLEU-4 & F1 & rec. & prec. \\
\midrule
\multicolumn{8}{@{}l}{\emph{YouCook2}} \\
one-level RL & $116.20\pm1.30$ & $18.07\pm0.04$ & $15.55\pm0.02$ & $10.08\pm0.13$ & $45.16\pm0.19$ & $43.41\pm0.01$ & $47.06\pm0.40$ \\
\quad + MBR distillation & $118.18\pm1.24$ & $18.37\pm0.01$ & $15.65\pm0.04$ & $10.16\pm0.15$ & $45.46\pm0.22$ & $43.47\pm0.11$ & $47.64\pm0.37$ \\
\method{} (T5-base) & $99.66\pm0.80$ & $16.19\pm0.13$ & $12.96\pm0.05$ & $8.40\pm0.05$ & $40.54\pm0.27$ & $37.15\pm0.22$ & $44.60\pm0.35$ \\
hierarchy + rewards & $118.27\pm0.83$ & $18.47\pm0.04$ & $15.40\pm0.04$ & $9.81\pm0.07$ & $44.31\pm0.12$ & $42.09\pm0.28$ & $46.77\pm0.09$ \\
\quad shared advantage & $112.96\pm1.33$ & $17.86\pm0.15$ & $15.39\pm0.27$ & $9.52\pm0.07$ & $44.93\pm0.38$ & $43.55\pm0.28$ & $46.40\pm0.51$ \\
full & $139.83\pm0.83$ & $19.78\pm0.08$ & $16.77\pm0.06$ & $11.91\pm0.15$ & $45.44\pm0.17$ & $40.89\pm0.12$ & $51.15\pm0.25$ \\
rewards after consensus & $126.23\pm1.59$ & $19.08\pm0.13$ & $16.25\pm0.14$ & $10.89\pm0.22$ & $46.03\pm0.02$ & $43.96\pm0.07$ & $48.30\pm0.06$ \\
\midrule
\multicolumn{8}{@{}l}{\emph{ViTT}} \\
one-level RL & $67.78\pm0.20$ & $12.11\pm0.05$ & $17.81\pm0.07$ & $1.31\pm0.07$ & $52.60\pm0.37$ & $50.50\pm0.63$ & $54.90\pm0.27$ \\
\quad + MBR distillation & $69.01\pm0.36$ & $12.30\pm0.03$ & $17.88\pm0.03$ & $1.44\pm0.06$ & $52.75\pm0.34$ & $50.51\pm0.57$ & $55.21\pm0.17$ \\
\method{} (T5-base) & $62.56\pm0.12$ & $11.44\pm0.01$ & $16.95\pm0.03$ & $0.99\pm0.01$ & $50.86\pm0.03$ & $48.77\pm0.10$ & $53.15\pm0.16$ \\
hierarchy + rewards & $66.95\pm0.37$ & $12.20\pm0.07$ & $17.61\pm0.05$ & $1.27\pm0.01$ & $52.64\pm0.06$ & $51.56\pm0.36$ & $53.77\pm0.28$ \\
\quad shared advantage & $64.50\pm0.29$ & $11.77\pm0.11$ & $17.42\pm0.11$ & $1.18\pm0.05$ & $52.78\pm0.19$ & $52.39\pm0.38$ & $53.19\pm0.01$ \\
full & $76.64\pm0.44$ & $13.42\pm0.06$ & $18.72\pm0.03$ & $1.82\pm0.05$ & $53.28\pm0.05$ & $50.96\pm0.15$ & $55.82\pm0.13$ \\
rewards after consensus & $70.66\pm0.55$ & $12.64\pm0.03$ & $18.11\pm0.15$ & $1.23\pm0.05$ & $53.23\pm0.03$ & $51.55\pm0.28$ & $55.03\pm0.26$ \\
\midrule
\multicolumn{8}{@{}l}{\emph{Hierarchy + rewards, seed $1$ only}} \\
YouCook2, with correction & 119.92 & 18.40 & 15.33 & 9.91 & 44.15 & 41.70 & 46.91 \\
YouCook2, without correction & 116.95 & 18.29 & 15.49 & 9.94 & 44.33 & 42.70 & 46.10 \\
ViTT, with correction & 66.24 & 12.12 & 17.52 & 1.26 & 52.73 & 52.12 & 53.36 \\
ViTT, without correction & 65.26 & 12.06 & 17.42 & 1.09 & 52.93 & 52.34 & 53.54 \\
\bottomrule
\end{tabular*}
\end{table*}

%% file: sections/tab_t5.tex
\begin{table*}[!ht]
\centering
\caption{T5-base on the validation splits ($\times100$). Each \emph{final decoding} row applies beam search and time averaging to the model immediately above it (Appendix~\ref{sec:decoding}). Other rows use greedy decoding. Table~\ref{tab:main} evaluates the last model on ViTT test.}
\label{tab:t5-stages}
\scriptsize
\setlength{\tabcolsep}{2pt}
\begin{tabular*}{\textwidth}{@{\extracolsep{\fill}}lrrrrrrrrrrrrrr@{}}
\toprule
 & \multicolumn{7}{c}{YouCook2} & \multicolumn{7}{c}{ViTT} \\
\cmidrule(r{2pt}){2-8}\cmidrule(l{2pt}){9-15}
 & CIDEr & METEOR & SODA$_c$ & BLEU-4 & F1 & rec. & prec. & CIDEr & METEOR & SODA$_c$ & BLEU-4 & F1 & rec. & prec. \\
\midrule
hierarchy & 78.18 & 13.25 & 12.03 & 7.03 & 36.71 & 37.40 & 36.05 & 53.77 & 10.08 & 15.53 & 0.98 & 49.13 & 49.03 & 49.23 \\
\; + event rewards & 93.00 & 15.37 & 12.79 & 7.67 & 40.45 & 38.46 & 42.67 & 58.56 & 10.93 & 16.35 & 0.88 & 50.06 & 48.30 & 51.96 \\
\quad final decoding & 96.28 & 15.73 & 12.93 & 8.16 & 40.78 & 38.83 & 42.93 & 60.19 & 11.20 & 16.79 & 0.98 & 50.52 & 48.91 & 52.25 \\
\; + consensus distillation & 97.71 & 15.75 & 12.83 & 8.25 & 39.65 & 36.47 & 43.44 & 60.58 & 11.14 & 16.63 & 0.94 & 50.24 & 47.98 & 52.74 \\
\quad final decoding & 98.19 & 15.95 & 12.87 & 8.32 & 40.00 & 36.73 & 43.90 & 62.34 & 11.42 & 17.01 & 0.96 & 50.84 & 48.65 & 53.24 \\
\bottomrule
\end{tabular*}
\end{table*}

%% file: sections/tab_pairs.tex
\begin{table*}[!ht]
\centering
\caption{Paired differences ($\times100$, first minus second) with $95\%$ bootstrap intervals over videos. Bold differences have intervals excluding zero. Comparisons with STaRC use predictions that we generate with its released models (Appendix~\ref{sec:pairs}). In the ablation blocks, \emph{full} denotes the 9B model distilled from the midpoint (Table~\ref{tab:ablations}).}
\label{tab:pairs}
\footnotesize
\setlength{\tabcolsep}{1.75pt}
\begin{tabular*}{\textwidth}{@{\extracolsep{\fill}}lcccccc@{}}
\toprule
 & CIDEr & METEOR & BLEU-4 & F1 & recall & precision \\
\midrule
\multicolumn{7}{@{}l}{\emph{YouCook2 validation, main comparisons}} \\
\method{} (T5-base) vs.\ STaRC & {\boldmath$+17.66$} & {\boldmath$+2.08$} & {\boldmath$+1.57$} & {\boldmath$+5.65$} & {\boldmath$+5.20$} & {\boldmath$+6.20$} \\
 & [$12.73$, $22.59$] & [$1.54$, $2.64$] & [$1.00$, $2.19$] & [$4.47$, $6.83$] & [$4.03$, $6.34$] & [$4.89$, $7.56$] \\[1pt]
\method{} (Qwen3.5-9B) vs.\ STaRC & {\boldmath$+59.34$} & {\boldmath$+6.02$} & {\boldmath$+5.21$} & {\boldmath$+11.37$} & {\boldmath$+9.50$} & {\boldmath$+13.89$} \\
 & [$52.14$, $66.27$] & [$5.29$, $6.70$] & [$4.35$, $6.04$] & [$10.03$, $12.68$] & [$8.09$, $10.82$] & [$12.36$, $15.42$] \\[1pt]
9B vs.\ one-level RL & {\boldmath$+25.84$} & {\boldmath$+1.89$} & {\boldmath$+2.00$} & $+0.92$ & {\boldmath$-2.36$} & {\boldmath$+5.31$} \\
 & [$20.29$, $31.29$] & [$1.33$, $2.42$] & [$1.24$, $2.71$] & [$-0.08$, $1.91$] & [$-3.41$, $-1.31$] & [$4.23$, $6.43$] \\[1pt]
9B vs.\ one-level RL + MBR distillation & {\boldmath$+23.15$} & {\boldmath$+1.51$} & {\boldmath$+1.92$} & $+0.60$ & {\boldmath$-2.35$} & {\boldmath$+4.60$} \\
 & [$17.86$, $28.46$] & [$1.00$, $2.00$] & [$1.24$, $2.60$] & [$-0.37$, $1.54$] & [$-3.36$, $-1.33$] & [$3.55$, $5.67$] \\[1pt]
\multicolumn{7}{@{}l}{\emph{YouCook2 validation, ablations}} \\
hierarchy + rewards vs.\ hierarchy & {\boldmath$+21.62$} & {\boldmath$+2.73$} & {\boldmath$+1.60$} & {\boldmath$+4.15$} & {\boldmath$+2.34$} & {\boldmath$+6.11$} \\
 & [$16.54$, $26.80$] & [$2.24$, $3.22$] & [$0.94$, $2.27$] & [$3.21$, $5.11$] & [$1.37$, $3.30$] & [$5.03$, $7.23$] \\[1pt]
full vs.\ hierarchy + rewards & {\boldmath$+17.61$} & {\boldmath$+1.17$} & {\boldmath$+1.44$} & $+0.69$ & {\boldmath$-2.20$} & {\boldmath$+4.63$} \\
 & [$13.36$, $22.09$] & [$0.74$, $1.61$] & [$0.91$, $1.99$] & [$-0.06$, $1.47$] & [$-2.99$, $-1.42$] & [$3.73$, $5.57$] \\[1pt]
full vs.\ rewards after consensus & {\boldmath$+9.16$} & $+0.37$ & {\boldmath$+0.57$} & {\boldmath$-0.97$} & {\boldmath$-3.74$} & {\boldmath$+2.84$} \\
 & [$4.79$, $13.51$] & [$-0.02$, $0.76$] & [$0.02$, $1.13$] & [$-1.73$, $-0.22$] & [$-4.59$, $-2.92$] & [$1.96$, $3.71$] \\[1pt]
full vs.\ from reward-trained weights & {\boldmath$+4.58$} & $+0.06$ & {\boldmath$+0.65$} & $+0.21$ & $-0.17$ & {\boldmath$+0.78$} \\
 & [$0.95$, $8.25$] & [$-0.28$, $0.40$] & [$0.22$, $1.08$] & [$-0.42$, $0.81$] & [$-0.81$, $0.47$] & [$0.06$, $1.45$] \\[1pt]
full vs.\ best rollout as target & {\boldmath$+11.01$} & {\boldmath$+0.83$} & {\boldmath$+0.87$} & $+0.64$ & {\boldmath$-0.78$} & {\boldmath$+2.71$} \\
 & [$6.78$, $15.31$] & [$0.42$, $1.23$] & [$0.38$, $1.36$] & [$-0.04$, $1.33$] & [$-1.50$, $-0.06$] & [$1.92$, $3.53$] \\[1pt]
full vs.\ frozen sampling policies & {\boldmath$+8.82$} & {\boldmath$+0.68$} & {\boldmath$+0.65$} & $+0.46$ & {\boldmath$-1.14$} & {\boldmath$+2.77$} \\
 & [$4.48$, $13.25$] & [$0.27$, $1.08$] & [$0.13$, $1.18$] & [$-0.24$, $1.16$] & [$-1.83$, $-0.42$] & [$1.96$, $3.62$] \\[1pt]
length-matched plans & {\boldmath$+8.34$} & {\boldmath$+0.58$} & {\boldmath$+0.73$} & {\boldmath$+0.93$} & $+0.53$ & {\boldmath$+1.41$} \\
\quad vs.\ hierarchy + rewards & [$4.48$, $12.28$] & [$0.20$, $0.96$] & [$0.23$, $1.21$] & [$0.30$, $1.58$] & [$-0.16$, $1.23$] & [$0.68$, $2.15$] \\[1pt]
length-matched plans & $+1.75$ & $+0.23$ & $+0.16$ & {\boldmath$+0.87$} & {\boldmath$+1.94$} & $-0.52$ \\
\quad vs.\ best rollout as target & [$-2.22$, $5.81$] & [$-0.13$, $0.60$] & [$-0.32$, $0.64$] & [$0.21$, $1.52$] & [$1.25$, $2.64$] & [$-1.29$, $0.21$] \\[1pt]
full vs.\ length-matched plans & {\boldmath$+9.26$} & {\boldmath$+0.59$} & {\boldmath$+0.72$} & $-0.24$ & {\boldmath$-2.72$} & {\boldmath$+3.23$} \\
 & [$5.41$, $12.90$] & [$0.26$, $0.94$] & [$0.31$, $1.15$] & [$-0.86$, $0.39$] & [$-3.37$, $-2.06$] & [$2.44$, $4.04$] \\[1pt]
\midrule
\multicolumn{7}{@{}l}{\emph{ViTT test, main comparisons}} \\
\method{} (T5-base) vs.\ STaRC & {\boldmath$+6.04$} & {\boldmath$+0.98$} & $+0.02$ & {\boldmath$+5.47$} & {\boldmath$+7.36$} & {\boldmath$+2.82$} \\
 & [$4.38$, $7.69$] & [$0.73$, $1.24$] & [$-0.15$, $0.19$] & [$4.89$, $6.05$] & [$6.73$, $7.99$] & [$2.23$, $3.39$] \\[1pt]
\method{} (Qwen3.5-9B) vs.\ STaRC & {\boldmath$+18.88$} & {\boldmath$+2.71$} & {\boldmath$+0.64$} & {\boldmath$+7.80$} & {\boldmath$+9.48$} & {\boldmath$+5.39$} \\
 & [$16.60$, $21.18$] & [$2.40$, $3.03$] & [$0.38$, $0.90$] & [$7.09$, $8.51$] & [$8.72$, $10.28$] & [$4.65$, $6.11$] \\[1pt]
9B vs.\ one-level RL & {\boldmath$+9.29$} & {\boldmath$+1.14$} & {\boldmath$+0.38$} & {\boldmath$+1.14$} & {\boldmath$+1.21$} & {\boldmath$+1.04$} \\
 & [$7.31$, $11.28$] & [$0.87$, $1.41$] & [$0.12$, $0.64$] & [$0.66$, $1.60$] & [$0.67$, $1.73$] & [$0.52$, $1.54$] \\[1pt]
9B vs.\ one-level RL + MBR distillation & {\boldmath$+7.93$} & {\boldmath$+0.97$} & {\boldmath$+0.28$} & {\boldmath$+1.25$} & {\boldmath$+1.47$} & {\boldmath$+0.96$} \\
 & [$6.06$, $9.79$] & [$0.72$, $1.21$] & [$0.03$, $0.54$] & [$0.79$, $1.70$] & [$0.95$, $1.98$] & [$0.46$, $1.45$] \\[1pt]
\multicolumn{7}{@{}l}{\emph{ViTT validation, ablations}} \\
hierarchy + rewards vs.\ hierarchy & {\boldmath$+9.76$} & {\boldmath$+1.55$} & {\boldmath$+0.44$} & {\boldmath$+2.09$} & $+0.47$ & {\boldmath$+3.69$} \\
 & [$7.80$, $11.65$] & [$1.28$, $1.81$] & [$0.21$, $0.66$] & [$1.61$, $2.57$] & [$-0.05$, $0.98$] & [$3.14$, $4.25$] \\[1pt]
full vs.\ hierarchy + rewards & {\boldmath$+7.52$} & {\boldmath$+0.99$} & {\boldmath$+0.41$} & $-0.33$ & {\boldmath$-2.27$} & {\boldmath$+1.87$} \\
 & [$6.15$, $8.88$] & [$0.80$, $1.19$] & [$0.23$, $0.60$] & [$-0.68$, $0.02$] & [$-2.67$, $-1.86$] & [$1.48$, $2.28$] \\[1pt]
full vs.\ rewards after consensus & {\boldmath$+3.81$} & {\boldmath$+0.50$} & {\boldmath$+0.40$} & {\boldmath$-0.56$} & {\boldmath$-1.66$} & {\boldmath$+0.74$} \\
 & [$2.46$, $5.20$] & [$0.31$, $0.69$] & [$0.18$, $0.62$] & [$-0.90$, $-0.21$] & [$-2.08$, $-1.25$] & [$0.36$, $1.13$] \\[1pt]
full vs.\ from reward-trained weights & {\boldmath$+2.35$} & {\boldmath$+0.26$} & {\boldmath$+0.18$} & $-0.25$ & {\boldmath$-1.01$} & {\boldmath$+0.66$} \\
 & [$1.25$, $3.49$] & [$0.11$, $0.42$] & [$0.02$, $0.35$] & [$-0.55$, $0.05$] & [$-1.37$, $-0.65$] & [$0.33$, $1.00$] \\[1pt]
full vs.\ best rollout as target & {\boldmath$+6.07$} & {\boldmath$+0.94$} & {\boldmath$+0.41$} & $-0.35$ & {\boldmath$-1.89$} & {\boldmath$+1.41$} \\
 & [$4.63$, $7.51$] & [$0.75$, $1.13$] & [$0.21$, $0.62$] & [$-0.70$, $0.00$] & [$-2.30$, $-1.49$] & [$1.00$, $1.82$] \\[1pt]
full vs.\ frozen sampling policies & {\boldmath$+3.58$} & {\boldmath$+0.65$} & {\boldmath$+0.33$} & {\boldmath$-0.67$} & {\boldmath$-1.71$} & {\boldmath$+0.55$} \\
 & [$2.42$, $4.78$] & [$0.49$, $0.81$] & [$0.14$, $0.53$] & [$-0.98$, $-0.35$] & [$-2.08$, $-1.35$] & [$0.20$, $0.91$] \\[1pt]
length-matched plans & {\boldmath$+3.78$} & {\boldmath$+0.35$} & {\boldmath$+0.34$} & {\boldmath$+0.34$} & {\boldmath$+0.37$} & $+0.30$ \\
\quad vs.\ hierarchy + rewards & [$2.48$, $5.04$] & [$0.17$, $0.54$] & [$0.16$, $0.52$] & [$0.03$, $0.66$] & [$0.01$, $0.75$] & [$-0.07$, $0.65$] \\[1pt]
length-matched plans & {\boldmath$+2.33$} & {\boldmath$+0.30$} & {\boldmath$+0.34$} & $+0.32$ & {\boldmath$+0.76$} & $-0.15$ \\
\quad vs.\ best rollout as target & [$0.97$, $3.65$] & [$0.11$, $0.49$] & [$0.14$, $0.54$] & [$-0.02$, $0.66$] & [$0.39$, $1.13$] & [$-0.52$, $0.23$] \\[1pt]
full vs.\ length-matched plans & {\boldmath$+3.74$} & {\boldmath$+0.64$} & $+0.07$ & {\boldmath$-0.67$} & {\boldmath$-2.64$} & {\boldmath$+1.56$} \\
 & [$2.63$, $4.95$] & [$0.49$, $0.80$] & [$-0.09$, $0.24$] & [$-0.98$, $-0.35$] & [$-3.02$, $-2.27$] & [$1.23$, $1.92$] \\[1pt]
\bottomrule
\end{tabular*}
\end{table*}

%% file: sections/prompts.tex
\clearpage
\section{Prompts}
\label{sec:prompts}

To generate training subgoals, we append a worked example and the annotated events of one video to the instruction in Figure~\ref{fig:prompt-subgoal}. Figure~\ref{fig:prompt-request} shows the shared 9B prompt. It specifies the visible captions. Each row below the prompt pairs a subgoal ($>$) with its event. The episode ends at the video boundary, so no stop token is shown.

\begin{figure*}[!ht]
\centering
\fbox{\begin{minipage}{0.965\textwidth}
\footnotesize\raggedright\setlength{\parskip}{1pt}
You prepare training data for a system that annotates instructional videos in two levels. A planner first writes a subgoal, a few words that say what the next event is about. An executor then finds the event in the video and writes its caption.

You get the events of one video in order, with their times in seconds and captions \emph{[ViTT: and the start of what is said in them]}. Write the subgoal of every event.

A subgoal\\
-- has two to four plain words: the main action and its main object, in lower case, starting with a verb in the base form (``chop onions'', ``boil pasta'', ``mix dry ingredients'');\\
-- names the concrete thing that is handled, so that the subgoals of one video tell its events apart;\\
-- keeps one action. When a caption lists several actions, take the one that defines the event;\\
-- leaves out amounts, tools, places and manner, unless two events differ only in them;\\
-- uses words from the caption where they fit;\\ \emph{[ViTT: -- makes a terse caption concrete with the help of the narration (``Frying'' becomes ``fry fritters'');}\\
\emph{-- is ``introduce video'' for an opening or greeting and ``end video'' for a closing or outro. Use ``introduce'' and ``end'' only for these]}.

Answer with one line per event, ``number. subgoal'', and nothing else.
\end{minipage}}
\caption{Instruction for writing the subgoals of the annotated events. The parts in brackets are used for ViTT only.}
\label{fig:prompt-subgoal}
\end{figure*}

\begin{figure*}[!ht]
\centering
\fbox{\begin{minipage}{0.965\textwidth}
\footnotesize\raggedright\setlength{\parskip}{1pt}
\textbf{Prompt}\\{}
Below is the narration of an instructional video, with times in seconds, and likely section boundaries with a confidence from 1 to 9. Divide the video into its sections, in order. Write one line per section: [start-end] short title.\\{}
Video length: 139 seconds\\{}
Narration:\\{}
[11-16] Stippling is nothing more than using small little dots to create your areas of value.\\{}
[21-27] Right now I'm trying to randomly place each dot so that overall it looks fairly even.\\{}
[39-44] While I'm using a fine point marker for this demonstration so that you can see all the\\{}
[44-49] dots individually, typically you'll want to use something with a finer point, such as\\{}
[49-52] a ultra fine marker or even a ball point pen.\\{}
[62-65] To make areas darker, simply add more dots.\\{}
[82-88] To make this third box even darker, I'm going to continue to add more dots to it.\\{}
[90-95] I'm being careful to place each dot into empty spaces.\\{}
[106-110] By filling in the white spaces, we're making the value darker.\\{}
[134-135] By now I think you get the idea.\\{}
[136-136] Thanks for watching.\\{}
[137-138] If you enjoyed this video, please subscribe.\\{}
[138-139] And I'll see you in the next video.\\{}
Likely starts: 5:5, 11:8, 21:6, 39:6, 62:6, 82:6, 90:5, 106:6, 136:6\\{}
Likely ends: 11:6, 21:6, 39:6, 50:2, 62:6, 82:6, 90:5, 106:5, 132:5, 138:6\\{}
Seen in the frames: 0: intro outro showing introduction result; 8: drawing adding coloring making creating; 25: drawing adding making coloring creating; 57: drawing adding coloring making creating; 74: drawing adding coloring making creating color; 131: intro drawing adding showing coloring\\{}
Frames, one mark for two seconds: 0\,\framemark\,\framemark\,\framemark\,\framemark\,\framemark\;10\,\framemark\,\framemark\,\framemark\,\framemark\,\framemark\;20\,\framemark\,\framemark\,\framemark\,\framemark\,\framemark\;30\,\framemark\,\framemark\,\framemark\,\framemark\,\framemark\;40\,\framemark\,\framemark\,\framemark\,\framemark\,\framemark\;50\,\framemark\,\framemark\,\framemark\,\framemark\,\framemark\;60\,\framemark\,\framemark\,\framemark\,\framemark\,\framemark\;70\,\framemark\,\framemark\,\framemark\,\framemark\,\framemark\;80\,\framemark\,\framemark\,\framemark\,\framemark\,\framemark\;90\,\framemark\,\framemark\,\framemark\,\framemark\,\framemark\;100\,\framemark\,\framemark\,\framemark\,\framemark\,\framemark\;110\,\framemark\,\framemark\,\framemark\,\framemark\,\framemark\;120\,\framemark\,\framemark\,\framemark\,\framemark\,\framemark\;130\,\framemark\,\framemark\,\framemark\,\framemark\,\framemark

\textbf{Episode}\\{}
\textcolor{plannerc}{$>$ explain stippling}\quad \textcolor{executorc}{[11-21] explaining stippling}\\{}
\textcolor{plannerc}{$>$ place dots}\quad \textcolor{executorc}{[21-39] placing dots}\\{}
\textcolor{plannerc}{$>$ give marker tips}\quad \textcolor{executorc}{[39-62] giving out tips}\\{}
\textcolor{plannerc}{$>$ darken area}\quad \textcolor{executorc}{[62-85] darkening area}\\{}
\textcolor{plannerc}{$>$ add more dots}\quad \textcolor{executorc}{[85-133] adding more dots}\\{}
\textcolor{plannerc}{$>$ end video}\quad \textcolor{executorc}{[133-139] outro}
\end{minipage}}
\caption{A complete prompt of the 9B policies for a video of ViTT, and an episode in the format the policies are trained on. Each frame mark stands for one input embedding computed from two video frames. The planner writes the subgoals, and the executor writes the intervals and captions.}
\label{fig:prompt-request}
\end{figure*}

%% file: sections/qual_app.tex
\clearpage
\section{Example Outputs}
\label{sec:more_qual}

\begin{figure*}[!ht]
\centering
\includegraphics[width=\textwidth]{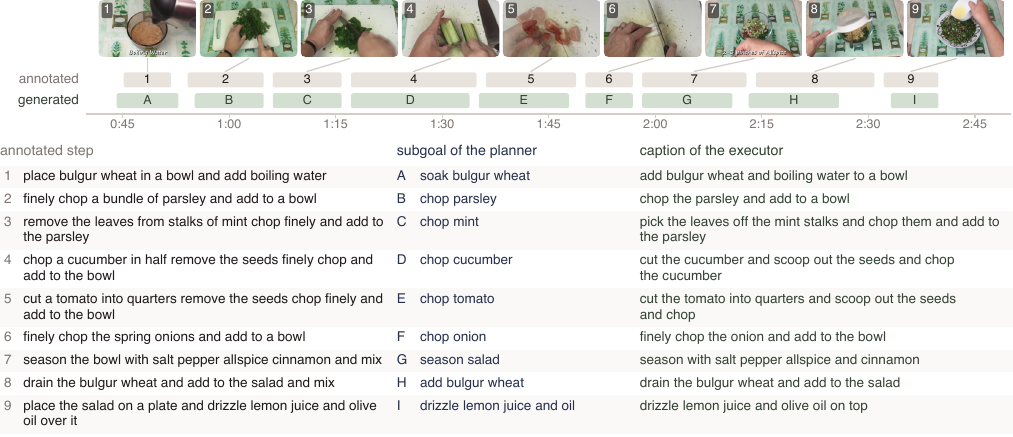}
\caption{Output of the 9B captioner for a validation video of YouCook2 on tabbouleh. Each row aligns an annotated step with the planner's subgoal and the executor's caption.}
\label{fig:qual}
\end{figure*}

\begin{figure*}[!ht]
\centering
\includegraphics[width=\textwidth]{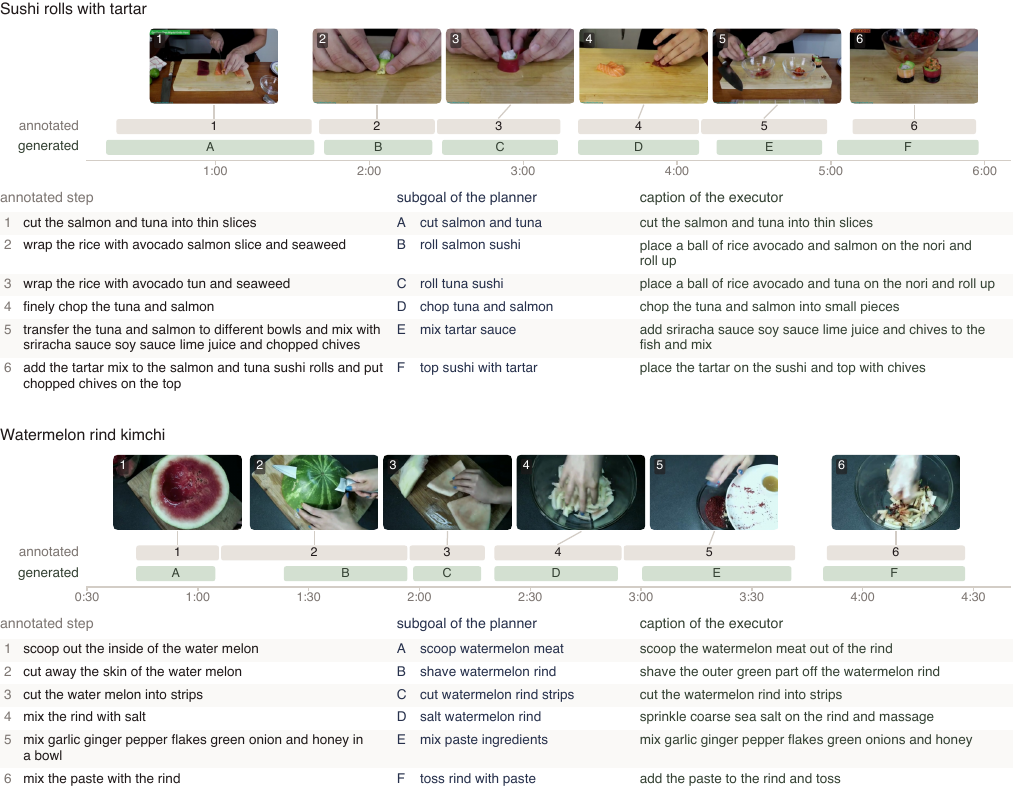}
\caption{Outputs of the 9B captioner for two more validation videos of YouCook2, in the format of Figure~\ref{fig:qual}.}
\label{fig:more_qual}
\end{figure*}

Figure~\ref{fig:qual} shows the episode that the 9B captioner writes for a validation video of YouCook2. The bulgur wheat is soaked at the beginning and returns after the salad has been seasoned. The planner gives the two moments different subgoals, and the executor separates them. Figure~\ref{fig:more_qual} shows two more episodes. In these three examples the model generates as many events as the reference contains. We display each sequence in temporal order, pairing rows by position. The timelines show how the interval boundaries differ.

The sushi video illustrates three uses of the same model family. Figure~\ref{fig:overview} combines sampled rollouts, Figure~\ref{fig:request} supplies selected subgoals to the executor, and Figure~\ref{fig:more_qual} shows the final model generating its own plan and events in one greedy pass. The different wordings and intervals reflect these different outputs.

%% file: sections/mechanisms.tex
\clearpage
\section{Caption Credit, Consensus Targets, and Subgoal Following}
\label{sec:mechanisms}

\subsection{Comparing Captions Across Turns}
\label{sec:mechanism-alignment}

\begin{figure}[!ht]
\centering
\includegraphics[width=\textwidth]{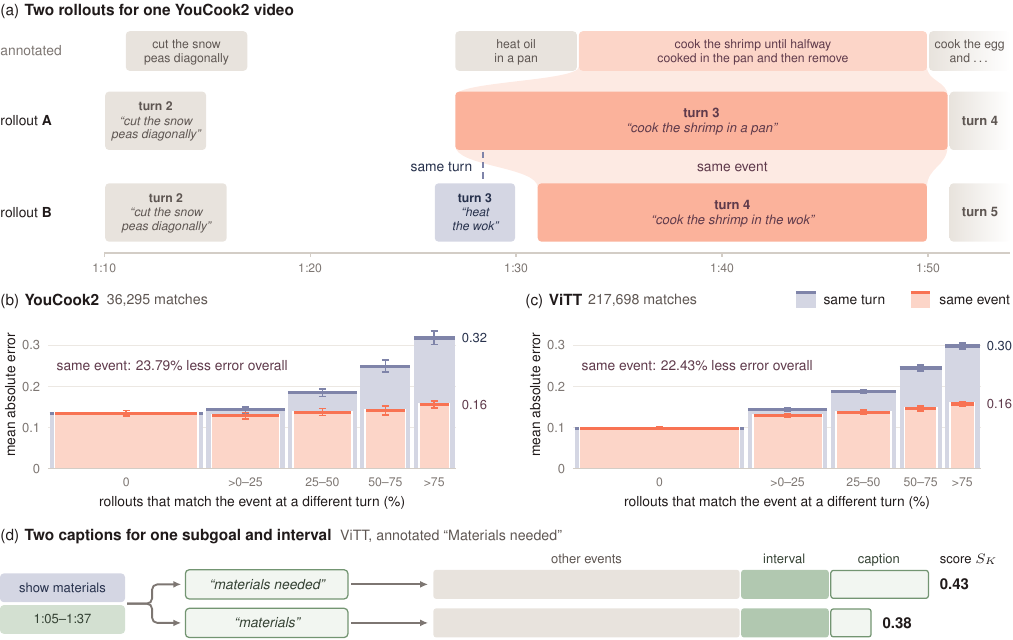}
\caption{Comparing captions of the same event on validation videos. (a)~The coral events match the same annotation. (b,~c)~We predict how similar a caption is to its annotation by the mean over other rollouts, for the same event or at the same turn. Eligible rollouts match this annotation and also have a match at this turn. The means exclude the smoothing and critic correction used in training. Columns start at zero, and their widths show the share of matches. Whiskers give $95\%$ intervals from $4{,}000$ video bootstrap samples. (d)~Bars split the final score $S_K$ into three parts. Only the caption part differs.}
\label{fig:event-alignment}
\end{figure}

At turn $3$ in Figure~\ref{fig:event-alignment}a, A describes cooking the shrimp while B describes heating the wok. B reaches the shrimp at turn $4$, so its fourth caption enters the average for A's third caption in Eq.~\eqref{eq:credit}.

\paragraph{Matching by event or by turn.}
Here and in Appendix~\ref{sec:mechanism-targets} we use the $16$ validation rollouts per video in Figure~\ref{fig:consensus} (reward-trained 9B, temperature $1$). For each reference separately, we predict how similar the caption at turn $k$ is to its matched annotation $j$. We average over the same eligible rollouts, using either their similarity to $j$ at any turn or their similarity at $k$ to whichever annotation they match.

Matching by event reduces mean absolute error by $23.79\%$ on YouCook2 ($36{,}295$ eligible matches) and $22.43\%$ on ViTT ($217{,}698$). Error roughly halves when over three quarters of eligible rollouts match $j$ at a different turn.

\paragraph{The contribution of one caption.}
The word “needed” explains the score gap in Figure~\ref{fig:event-alignment}d. We pair rollouts with the same history, subgoal, interval, matched annotation, and final length but different captions. We replace only each caption's similarity by its smoothed mean over other rollouts (Appendix~\ref{sec:hrl-details}), holding each rollout's matches and later events fixed. The mean squared score gap falls by $12.87\%$ over $494$ comparisons on YouCook2 and $9.04\%$ over $3{,}141$ on ViTT. We count each pair once per eligible turn and reference. Shared peer scores cancel in the difference.

\paragraph{Sensitivity to rematching.}
For each pair of rollouts matched to the same annotation, we substitute each caption for the other if their normalized texts differ. We fix all later outputs. After substitution, the original and recomputed matchings agree on $S_K$ within $10^{-10}$ for $99.55\%$ of $406{,}404$ replacements on YouCook2 and $99.25\%$ of $2{,}105{,}066$ on ViTT.

\clearpage
\subsection{Comparing Targets at the Same Event Count}
\label{sec:mechanism-targets}

Does composition help by dropping events? In Table~\ref{tab:ablations} we match the mean event count each training round. Here we compare targets before distillation, fixing the event count on each video.

\begin{figure}[!ht]
\centering
\includegraphics[width=\textwidth]{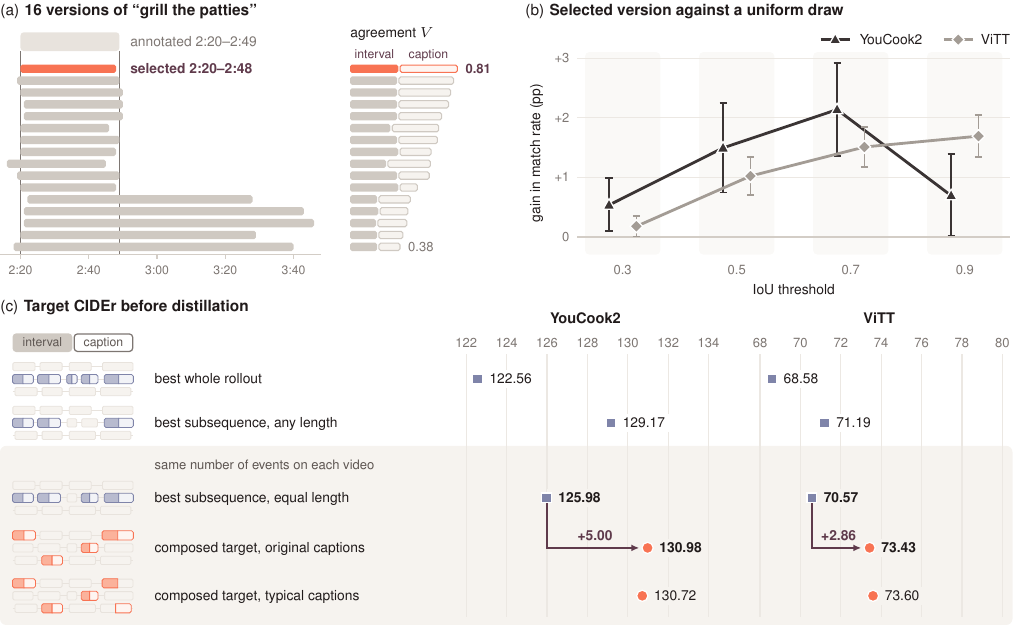}
\caption{Target quality on validation videos. (a)~We rank $16$ versions of a YouCook2 step by agreement $V$, which adds an interval part and a caption part. Vertical lines mark the annotated interval. (b)~We compare the selected version with a uniform draw from the same step by how often each matches any annotated event. Whiskers give $95\%$ intervals from $4{,}000$ paired video bootstrap samples. (c)~We select every target by agreement $V$ from the same $16$ rollouts. The diagrams sketch which intervals and captions each target takes. Each subsequence comes from one rollout. Arrows give the gain when both targets have the same number of events on each video. The last row follows the rule used in training, where each step takes the caption most similar to those of its other versions.}
\label{fig:target-choices}
\end{figure}

\paragraph{Matching the event count on each video.}
For a composed plan of length $L$, we take the $L$ events with highest $V$ from each rollout long enough to supply them and restore their original order. We keep the subsequence with the highest total $V$ across rollouts. Every video admits such a subsequence. Composition searches across rollouts under the support and timing constraints of Section~\ref{sec:opd}. With the original captions, it improves target CIDEr over the equal-length subsequence by $5.00$ on YouCook2 and $2.86$ on ViTT. We use annotations only for scoring and compute differences before rounding.

\paragraph{Choosing the wording.}
Selecting the caption most similar to the other versions changes $20.16\%$ of captions on YouCook2 and $12.56\%$ on ViTT. The gains over equal-length subsequences remain $4.74$ and $3.03$ CIDEr points.

\paragraph{Allowing any length.}
The first two rows of Figure~\ref{fig:target-choices}c compare the best whole rollout with the best subsequence from any one rollout. We try all nonzero lengths under the same objective (Appendix~\ref{sec:opd-details}), keeping $c=1.3$ and $\bar M$ fixed. Allowing subsequences raises target CIDEr by $6.60$ on YouCook2 and $2.61$ on ViTT. Dropping events thus accounts for part of the gain over whole rollouts. At equal length, composition adds $5.00$ and $2.86$.

\paragraph{Selecting an interval.}
Several versions of “grill the patties” extend past the annotation. We average match rates over references and then over selected steps. At IoU $0.7$, choosing the highest-$V$ version over a uniform draw gains $2.13$ percentage points across $2{,}823$ steps on YouCook2 and $1.51$ across $6{,}720$ on ViTT.

\clearpage
\subsection{Temporal Gaps in Targets and Predictions}
\label{sec:mechanism-gaps}

Consecutive annotated events in ViTT share a boundary. Starting at the previous endpoint can therefore locate the next step even if the executor ignores the request. When a request skips a step, this shortcut can lead the executor to the intervening step. We ask how often adjacent events in the training targets share a boundary and how often the trained executor reuses the previous endpoint.

\begin{figure}[!ht]
\centering
\includegraphics[width=\textwidth]{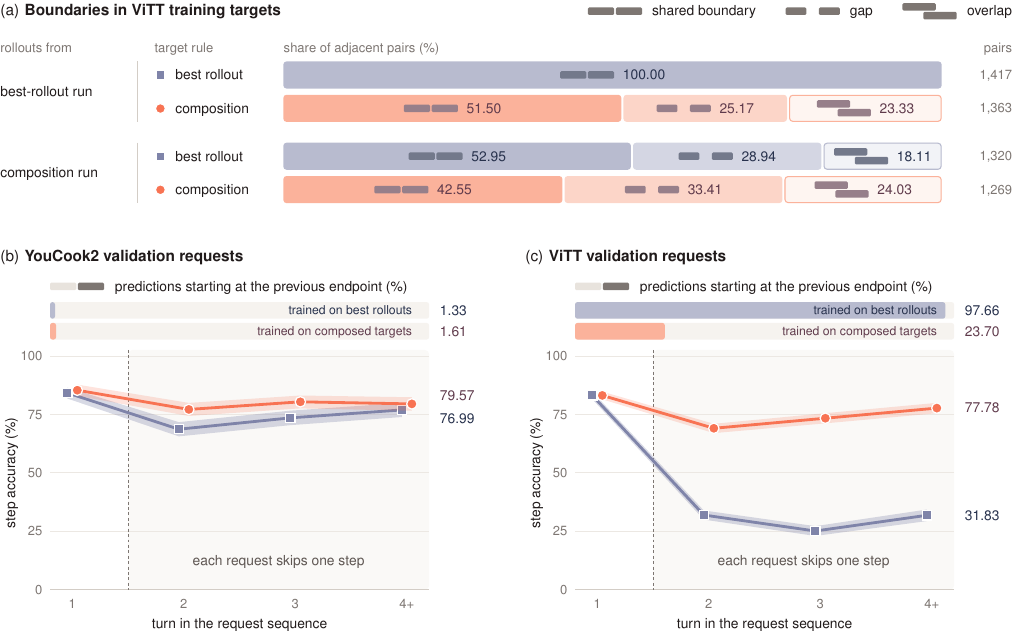}
\caption{Boundaries in ViTT training targets and predictions on validation videos. (a)~We replay both target rules on identical subsets of rollouts from two training runs, one per rule. Counts refer to adjacent pairs of events, whose boundaries we compare at whole-second precision. (b,~c)~We ask the executors trained with the two rules for odd and even steps separately, so each request after turn $1$ skips one step. Bars give the share of these requests whose predicted interval starts at the previous endpoint. Points give the fraction of requests at each turn whose predicted interval best matches the requested step. We pool turns from $4$ onward. Colored bands give $95\%$ intervals from $4{,}000$ video bootstrap samples.}
\label{fig:temporal-gaps}
\end{figure}

\paragraph{Replaying the two target rules.}
We use two 9B distillation runs with seed $1$, one per target rule. Every five rounds we record rollouts for the same eight of the $45$ training videos in both runs. For each of the $80$ videos per run, we draw three new subsets of $13$ from its $18$ rollouts. Applying both rules to each subset yields $960$ targets for the comparison.

For samples from the best-rollout run, composing targets lowers the share of adjacent pairs with a common boundary from $100.00\%$ to $51.50\%$. For samples from the composition run, the share falls from $52.95\%$ to $42.55\%$. The share of adjacent pairs at least five seconds apart rises from $0.00\%$ to $5.80\%$ and from $8.79\%$ to $12.77\%$, respectively.

\paragraph{Following later requests.}
We split the ViTT requests in Table~\ref{tab:requests} by turn. Each model locates $1{,}710$ of $2{,}055$ first requests ($83.21\%$). On the $5{,}223$ later requests, the executor trained on whole rollouts starts at the previous endpoint $97.66\%$ of the time and locates $29.58\%$ correctly. With composed targets these rates are $23.70\%$ and $72.91\%$. Among the $746$ second requests where both models give the same first interval and caption, accuracy rises from $33.24\%$ to $71.98\%$.

\paragraph{Comparison with YouCook2.}
On YouCook2 both executors rarely reuse the boundary ($1.33\%$ and $1.61\%$), yet accuracy on later requests rises from $73.12\%$ to $79.02\%$. We next vary the request directly.

\clearpage
\subsection{Changing the Requested Subgoal}
\label{sec:mechanism-switch}

An executor that always skips one step could do well when we request every other step. We therefore ask for steps $1$ and $2$ in one episode and steps $1$ and $3$ in another. Within each model the first request, predicted interval, and caption are identical across episodes. Only the second request changes.

\begin{figure}[!ht]
\centering
\includegraphics[width=\textwidth]{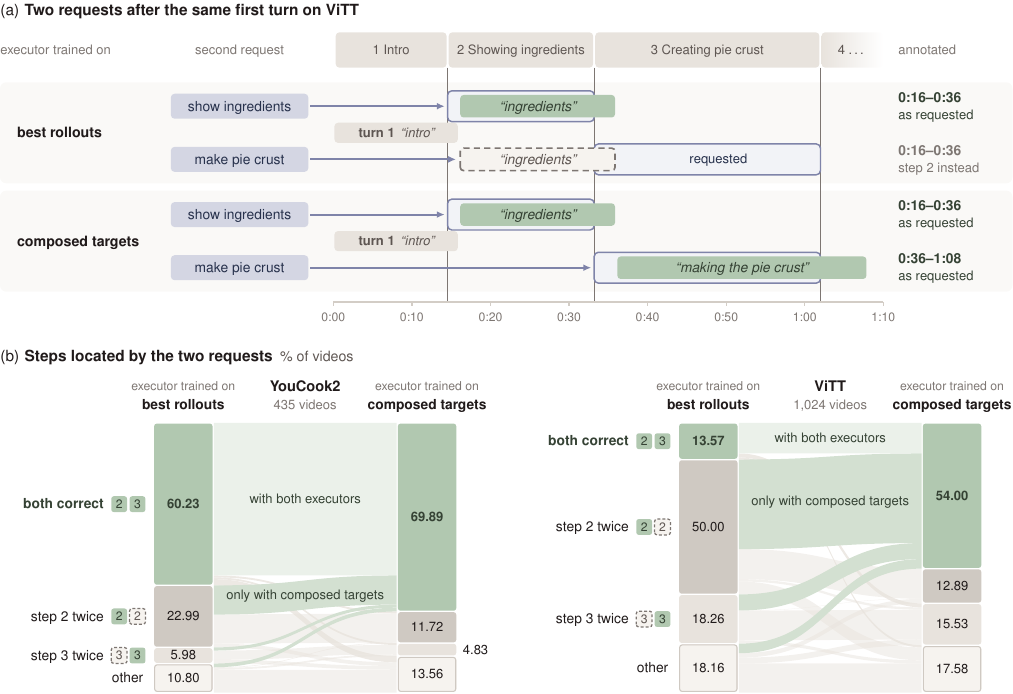}
\caption{Changing only the second request on validation videos. (a)~Vertical lines mark the annotated boundaries of one ViTT video. Outlined boxes mark the requested step, and dashed boxes a prediction at another step. Both executors locate the ingredients. When asked to make the pie crust instead, only the executor trained on composed targets moves to the third step. (b)~Each video contributes one pair of requests, for steps $2$ and $3$. We assign each predicted interval to the step with the highest positive IoU. Ribbons follow the videos from one executor to the other. Gray ribbons from a top block are pairs that only the executor trained on best rollouts gets right. The middle blocks count pairs assigned twice to step $2$ or twice to step $3$. All remaining pairs, including ties, count as other.}
\label{fig:subgoal-switch}
\end{figure}

\paragraph{Scoring a pair.}
We take the first two turns of the complete and odd sequences in Appendix~\ref{sec:request-details}. We supply subgoal phrases without step numbers or timestamps. We use every validation video with at least three annotated steps and distinct phrases for steps $2$ and $3$. Table~\ref{tab:requests} scores individual requests and allows ties. Here we require a unique match for each request so that the same interval cannot count as correct twice.

\paragraph{Locating both alternatives.}
On ViTT the best-rollout model returns step $2$ twice on $512$ of $1{,}024$ videos. With composed targets this count falls to $132$, while the number of correct pairs rises from $139$ to $553$.

On YouCook2, correct pairs rise from $262$ to $304$ out of $435$. Accuracy changes little for step $2$ ($87.82\%$ and $87.59\%$) but rises from $70.11\%$ to $79.31\%$ when the request skips ahead to step $3$.

\paragraph{Matching the history across models.}
We restrict the comparison to videos on which the two executors give the same first interval and caption. The number of correct pairs rises from $84$ to $307$ on the $558$ remaining ViTT videos and from $44$ to $49$ on the $72$ remaining YouCook2 videos.